\documentclass[10pt,twocolumn,letterpaper]{article}

\usepackage[pagenumbers]{cvpr} 

\usepackage[T1]{fontenc} 

\usepackage{cuted}    
\usepackage{currfile} 
\usepackage{caption}  
\usepackage[table]{xcolor}

\definecolor{cvprblue}{rgb}{0.21,0.49,0.74}
\usepackage{multirow}
\usepackage[pagebackref,breaklinks,colorlinks,allcolors=cvprblue]{hyperref}

\def\confName{CVPR}
\def\confYear{2027}

\def\methodName{RealRecon}

\title{\methodName{}: Learning 3D Reconstruction on Real-World Data}

\author{Nicolas von Lützow \qquad Katharina Schmid \qquad Matthias Nießner\\
Technical University of Munich
}

\begin{document}
\maketitle

\begin{strip}
    \vspace{-2\baselineskip} 
    \centering
    \includegraphics[width=\textwidth]{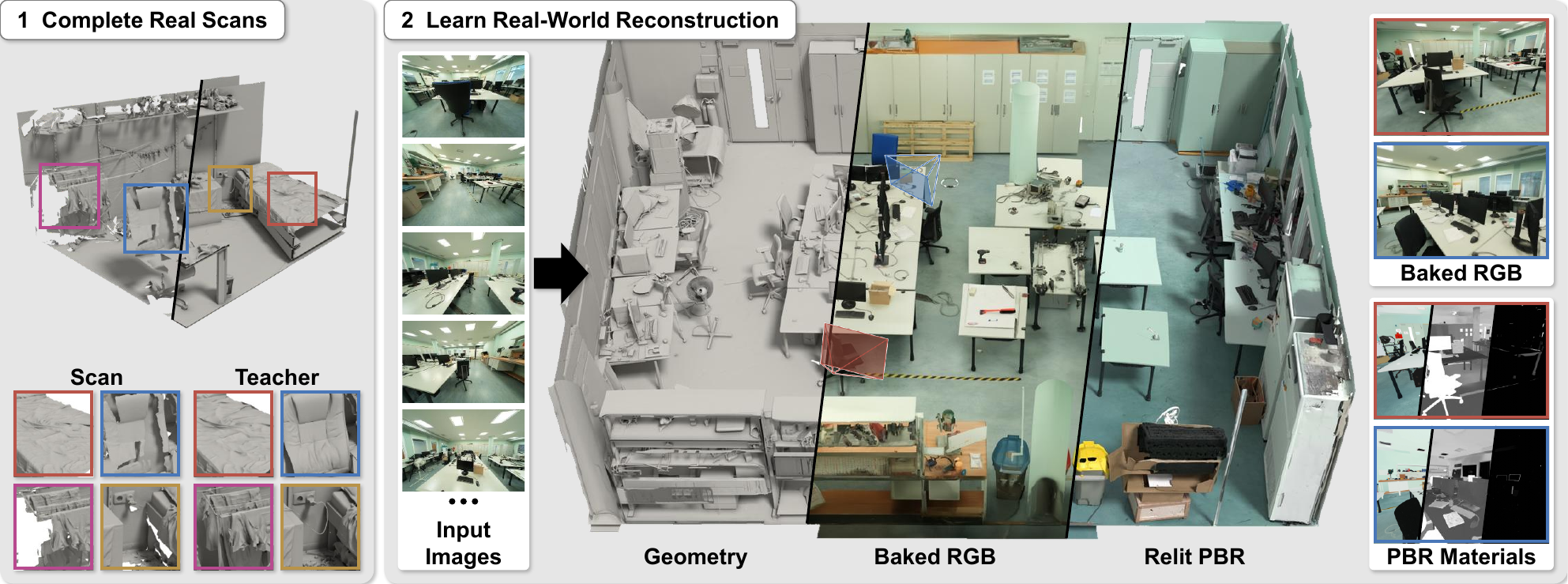}
    \captionsetup{hypcap=false}
    \captionof{figure}{\methodName{} learns generative 3D reconstruction from real-world data. (1) A teacher completes real-world scans, which yields complete training targets. (2) A student trained on these targets and on synthetic scenes reconstructs complete scenes from posed images alone, with detailed geometry, an RGB texture with baked-in lighting, and PBR materials that can be relit under new lighting.}
    \captionsetup{hypcap=true}
    \label{fig:teaser}%
\end{strip}

\begin{abstract}
3D generative models reconstruct complete and detailed geometry from a handful of images, yet they learn almost exclusively from synthetic data, since real-world captures are incomplete and cannot trivially serve as targets for denoising-based training.
We present \methodName{}, which facilitates training a scene-level generative 3D reconstruction model on real-world data.
A teacher trained on synthetic scenes with simulated scans completes real-world scans.
A student is then trained on the completed scenes for 3D reconstruction from posed images, exposing it to real-world images and geometry.
\methodName{} outperforms state-of-the-art baselines for scene reconstruction on real-world datasets, and its teacher those for scan completion.
For appearance, a single texture model generates physically based materials together with an RGB texture that bakes the lighting of the capture.
Unlike materials, this texture can be supervised from real images, so that appearance is trained on real-world data too, and it matches the captures more closely than relit materials.
\end{abstract}
    
\section{Introduction}
\label{sec:intro}

Generative 3D models have made remarkable progress, producing high-fidelity, complete, and editable 3D assets from only a few input images.
Recently, these object-level priors have been lifted to entire scenes, enabling complete 3D reconstructions of indoor environments from multi-view captures.
Such reconstructions are fundamental to a wide range of applications, \eg, content creation, AR/VR, robotics, and embodied AI, all of which ultimately operate on captures of the real world.
However, state-of-the-art 3D generative models are trained almost exclusively on synthetic data.
In order to close the resulting synthetic-to-real gap and to leverage the steadily growing amount of real-world captures that pair images with scans, \eg, from laser scanners or LiDAR, as additional training data, it is thus crucial to learn 3D generative priors directly from real-world data.

Unfortunately, real-world 3D data is incomplete by design.
Even high-end laser scans only observe surfaces along the line of sight of the sensor, leaving occluded regions, \eg, behind furniture, inside shelves, or underneath tables, unobserved.
This is particularly problematic for diffusion and flow matching models, whose training relies on a clean target sample that is noised holistically and then recovered by the denoiser.
If parts of this target are unknown, the corresponding regions cannot be noised or supervised in a meaningful way.
At the same time, it is hard to separate them from the observed regions, since the denoiser usually operates jointly on all tokens of a compact latent space which has no distinct local bounds.
Moreover, observations tend to be missing exactly where geometry is most intricate, which is also where synthetic and real-world scenes differ most.

Existing approaches largely follow one of two directions.
The first~\cite{daiSgnnSparseGenerative2020, mengSeen2SceneCompletingRealistic2026} learns directly from real-world scans, either by training a model to predict a scan from a less complete version of it or by restricting the training objective to observed regions.
As their targets are scans, they cannot model occluded surfaces or guarantee complete outputs.
The second~\cite{schmidGenReconBridgingGenerative2026, zhangWorldReconGenerativeMultiView2026, noguchiT3lescopeArbitraryResolutionHighFidelity2026} does not train on real-world data and instead relies on 2D feature extractors~\cite{simeoniDINOv32025a} or feed-forward reconstructors~\cite{wangVGGT$O$2026} to bridge the domain gap to real images at test time.
While this transfer works well for the image inputs, the output of the models remains biased towards the surfaces, arrangements, and shapes that appear in synthetic data.
Existing methods either output only scan-style scenes or rely on external priors for domain transfer.

In this work, we propose \methodName{}, a new approach for training complete 3D generative priors on incomplete real-world data (\cref{fig:teaser}).
Our main idea is to first complete real-world scans and then use the completions as training targets.
To this end, a scan-conditioned teacher is trained on synthetic scenes with simulated scans.
Since the scan strongly constrains the generation, the teacher readily transfers to real-world scans, completing them and even recovering fine details that are lost in Poisson mesh reconstruction.
Its completions supervise a student that is conditioned only on images and trained with an unmasked denoising objective.
In addition, we introduce a texture model that jointly generates physically based rendering (PBR) materials and an RGB texture with baked-in lighting, which allows us to supervise appearance on real-world captures.
Experiments on real-world scenes show that \methodName{} outperforms prior reconstruction methods, that the teacher outperforms prior scan completion methods, and that the RGB texture is closer to real captures than relit materials.
\noindent
In summary, our contributions are:
\begin{itemize}
    \item A teacher-student formulation for training 3D generative priors on incomplete real-world data,
    which leverages scan information to create high-quality real-world completions, which then enables unmasked, image-only denoising training on real-world scenes.
    \item A joint appearance model that generates PBR materials alongside an RGB texture, which enables training appearance directly on real-world data.
\end{itemize}

\section{Related Work} 
\label{sec:related}

\begin{figure*}[t]
\centering
\includegraphics[width=\textwidth]{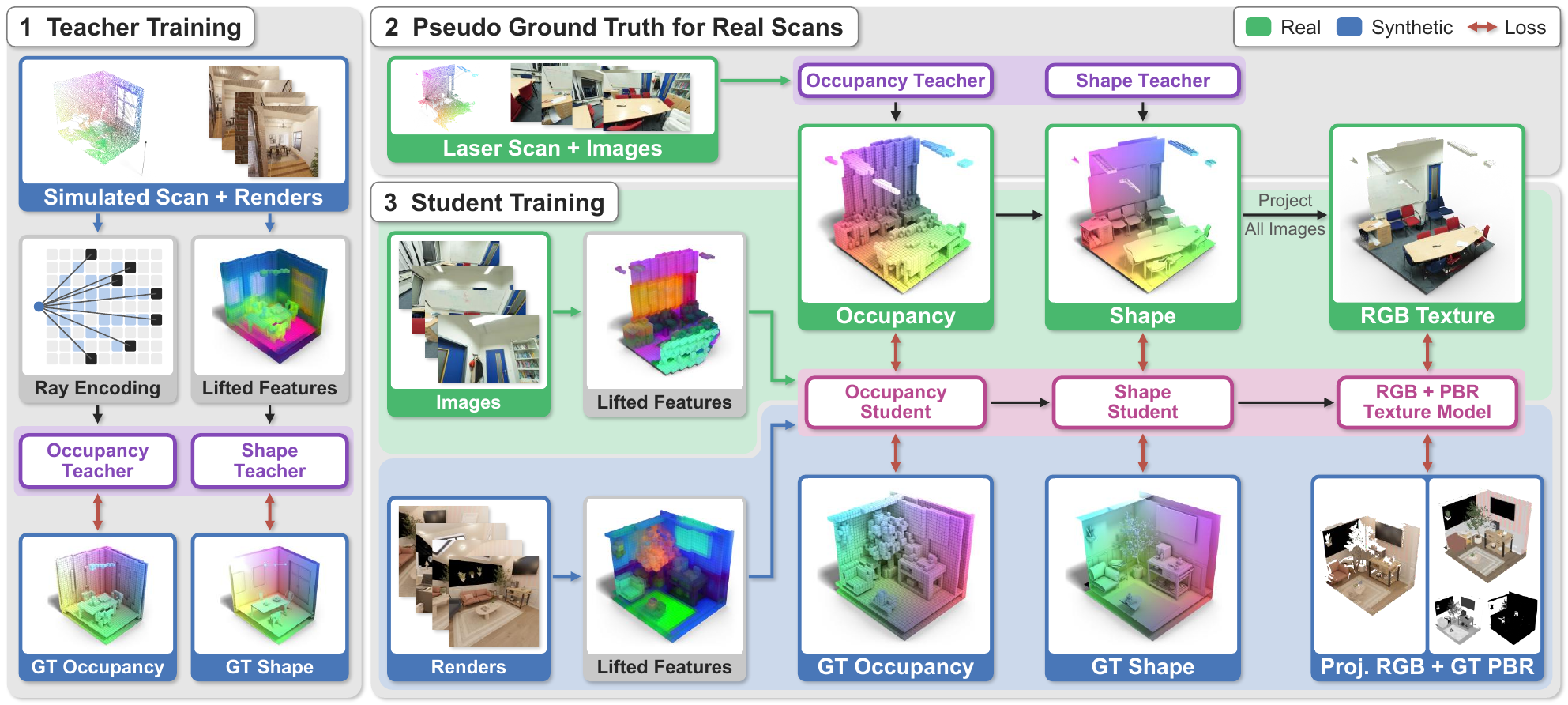}
\caption{Overview of \methodName{}. (1) Teachers for occupancy and shape are trained on synthetic scenes with simulated scans, conditioned on the encoded scan rays and the lifted image features. (2) Applied to real-world scans, they complete the unobserved regions while staying faithful to the observed ones, which yields complete targets. An RGB texture target is obtained by projecting all images onto the completed geometry. (3) Image-conditioned students are trained on these targets together with synthetic scenes. The texture model jointly generates an RGB texture and PBR materials.}
\label{fig:overview}
\end{figure*}

\paragraph{Multi-view 3D reconstruction.}
Classical multi-view reconstruction recovers geometry through photometric consistency, from structure-from-motion and multi-view stereo~\cite{schonbergerStructurefrommotionRevisited2016a, schonbergerPixelwiseViewSelection2016} to neural implicit surfaces~\cite{liNeuralangeloHighfidelityNeural2023} and Gaussian splatting~\cite{kerbl3dGaussianSplatting2023, huang2DGaussianSplatting2024b}.
Driven by observations alone, these methods leave weakly textured, occluded, and unobserved regions under-constrained.
Feed-forward models instead learn geometric priors and regress depth or pointmaps~\cite{wangDust3rGeometric3d2024, wangVggtVisualGeometry2025, linDepthAnything32025a}, fused volumes~\cite{sunNeuralreconRealtimeCoherent2021}, or 3D Gaussians~\cite{charatanPixelsplat3dGaussian2024, chenMVSplatEfficient3D2025a} directly from images, but do not complete unobserved regions.
Diffusion-based approaches complete scenes in image space by synthesizing novel views~\cite{wuReconfusion3dReconstruction2024, gaoCAT3DCreateAnything2024}, but recover 3D only through a subsequent reconstruction from these views.
In contrast, we directly generate complete 3D scenes, including regions that no input view observes.

\paragraph{Generative 3D priors for reconstruction.}
Native 3D generative models learn priors directly in 3D and generate high-fidelity assets from a single image~\cite{xiangStructured3dLatents2025, xiangNativeCompactStructured2026, zhaoHunyuan3D20Scaling2026}.
Recent works condition such models on multiple views by aligning image features with the 3D grid~\cite{liPixal3DPixelAligned3D2026, schmidGenReconBridgingGenerative2026, noguchiT3lescopeArbitraryResolutionHighFidelity2026}.
At the scene level, latent 3D diffusion models generate unbounded scenes patch by patch~\cite{wuBlockFusionExpandable3D2024, mengLt3sdLatentTrees2025}.
GenRecon~\cite{schmidGenReconBridgingGenerative2026} brings object-level native 3D priors to scene reconstruction by combining image feature alignment with full-scene inference on overlapping chunks.
All of these models are trained on synthetic 3D data.
Image-conditioned ones transfer to real captures through foundation features~\cite{simeoniDINOv32025a} or multi-view priors that were trained on real data~\cite{noguchiT3lescopeArbitraryResolutionHighFidelity2026, zhangWorldReconGenerativeMultiView2026}.
We retain this model class and its pretrained priors but additionally train on real-world captures.

\paragraph{Learning from real-world data.}
Real-world 3D data~\cite{daiScannetRichlyannotated3d2017, changMatterport3DLearningRGBD2017, yeshwanthScannetHighfidelityDataset2023a, baruchARKitScenesDiverseRealWorld2022, delitzasScenefun3dFinegrainedFunctionality2024} is inherently incomplete, which has motivated learning from partial supervision.
SG-NN~\cite{daiSgnnSparseGenerative2020} and SPSG~\cite{daiSpsgSelfsupervisedPhotometric2021} learn scan completion in a self-supervised fashion by predicting a more complete scan from a less complete one, with losses restricted to observed regions.
Seen2Scene~\cite{mengSeen2SceneCompletingRealistic2026} brings this idea to generative modeling by masking unobserved regions in its flow matching objective.
Since their supervision is itself incomplete, such models can at best reproduce complete scans, not complete scenes.
Pseudo-labeling instead lets a teacher model produce targets for unlabeled data~\cite{xieSelftrainingNoisyStudent2020}.
Depth Anything~\cite{yangDepthAnythingV22024, linDepthAnything32025a} trains a teacher on synthetic data, whose labels are more precise than real-world ones, and uses it to label real images for its students.
Our teacher additionally observes a modality the student does not, akin to learning with privileged information~\cite{vapnikNewLearningParadigm2009, chenLearningCheating2020}, and produces complete 3D targets.
Our latent space thus describes complete scenes only and can build on pretrained 3D autoencoders and generative priors.

\section{Method}
\label{sec:method}

Given posed images of a scene, \methodName{} generates its complete, textured 3D geometry.
We build on a multi-view conditioned 3D generative model (\cref{sec:prelim}) and improve its 3D lifting mechanism (\cref{sec:lifting}).
Training then proceeds in two steps (\cref{fig:overview}).
First, a scan- and image-conditioned teacher is trained on synthetic scenes with simulated scans and complete ground-truth geometry (\cref{sec:realdata}).
It is then applied to real-world scans and completes the 3D geometry.
Second, an image-conditioned student is trained on these real-world targets and the synthetic scenes.
Additionally, a single texture model learns to jointly generate PBR materials and RGB textures with baked-in lighting, which we supervise by backprojecting synthetic renders and real-world images onto the geometry (\cref{sec:texture}).
Finally, these chunk-level models generate whole scenes as overlapping chunks of a fixed metric size (\cref{sec:scene}).

\subsection{Preliminaries}
\label{sec:prelim}
We build on GenRecon~\cite{schmidGenReconBridgingGenerative2026}, which adapts the object-level generative model TRELLIS.2~\cite{xiangNativeCompactStructured2026} to reconstruct scenes from posed images as a set of overlapping chunks.
TRELLIS.2 generates a 3D asset in three stages, each a flow matching model~\cite{liuFlowStraightFast2022, lipmanFlowMatchingGenerative2023a}.
The occupancy stage generates the occupied voxels of a grid, the shape stage generates latents on these voxels that decode to a mesh, and the texture stage generates latents on the same voxels that decode to PBR materials.
GenRecon conditions each stage on DINOv3~\cite{simeoniDINOv32025a} features of the posed input images.
The tokens of a single image enter through cross-attention, while the features of all images are lifted onto the latent grid of the stage, \ie, backprojected using the camera poses and aggregated across views~\cite{wangIbrnetLearningMultiview2021}.
We denote the posed images of a chunk by $\mathcal{I}$, the generative model of a stage by $\Phi$, its latent by $\mathbf{z}$, and the lifted image features that condition it by $\mathbf{c}_{\mathrm{img}}(\mathcal{I})$.
The lifted features are added to the tokens of every transformer block through a zero-initialized linear layer, and the pretrained model is adapted with LoRA~\cite{huLoRALowRankAdaptation2021}.
At inference, the chunks span the full scene height and are arranged in an overlapping 2D grid, where they are denoised jointly and their updates are averaged in the overlaps~\cite{bar-talMultidiffusionFusingDiffusion2023}.

\subsection{Image Lifting}
\label{sec:lifting}
Lifting image features into 3D is what aligns the reconstruction with the input views.
GenRecon assigns each cell of the latent grid the feature of the nearest image patch.
Both the latent grid and the patch grid are coarse, however, which limits how precisely this alignment can be conveyed.
We therefore increase both resolutions.
On the image side, we follow Pixal3D~\cite{liPixal3DPixelAligned3D2026} and upsample the features with NAF~\cite{chambonNafZeroshotFeature2026}, which we sample bilinearly instead of picking the nearest one.
We concatenate the upsampled features with the original patch features to retain their regional context.
On the 3D side, we lift the features onto a grid that is $r$ times finer than the latent grid, so that the finer image features are not reduced to a single sample per latent cell.
Each of the $r^3$ sub-cells of a latent cell is projected into every view that contains it and samples a feature there.
To each sample, we append the direction from the sub-cell to the camera and the size of its footprint in the feature map~\cite{noguchiT3lescopeArbitraryResolutionHighFidelity2026}.
The samples of a sub-cell are then merged across views by a learned weighted average~\cite{wangIbrnetLearningMultiview2021}, which yields the fine feature volume $\mathbf{f}$.
A learned encoder $E$ reduces this volume to the latent grid, $\mathbf{c}_{\mathrm{img}} = E(\mathbf{f})$, by interleaving ConvNeXt blocks~\cite{liuConvnet2020s2022} with space-to-channel downsampling, as in TRELLIS.2.

We use this lifting in all stages and inject $\mathbf{c}_{\mathrm{img}}$ as in GenRecon.
For the shape and texture stages, we use a sparse encoder and populate only sub-cells of occupied voxels.
As the lifted features already carry all views, we disable the cross-attention to a single view by fixing its input to the null token.
The images then enter the model only through projection, which is flexible with respect to their shape.
We therefore lift them at their native aspect ratio instead of center cropping them, which preserves their full field of view.

\subsection{Learning from Incomplete Real-World Data}
\label{sec:realdata}
Real-world scenes cannot directly serve as denoising targets, since they miss surfaces not observed by the scanner.
We therefore first complete them with a teacher $\Phi_{\mathrm{T}}(\mathcal{I}, \mathcal{S})$, which is conditioned on the scan $\mathcal{S}$ in addition to the images.
Its completions then serve as targets for a student, which is conditioned on the images alone.
In practice, occupancy and shape each have their own teacher and student.

\paragraph{Scan conditioning.}
A scan consists of the returns of rays that are cast from one or more stations.
We condition on these rays rather than on a mesh reconstructed from them, \eg, with Poisson surface reconstruction~\cite{kazhdanPoissonSurfaceReconstruction2006a, kazhdanScreenedPoissonSurface2013}, since meshing loses detail and is unreliable for sparse captures.
A return signifies a surface at its end point, and its ray signifies free space along the way.
Following OctoMap~\cite{hornungOctoMapEfficientProbabilistic2013}, we encode for every voxel $\mathbf{x}$ of a fine grid the returns $h$ that end in it and the rays $m$ that pass through it, together with the numbers of stations $s_h$ and $s_m$ they originate from,
\begin{equation}
    \mathbf{g}(\mathbf{x}) = \big(h(\mathbf{x}),\, m(\mathbf{x}),\, s_h(\mathbf{x}),\, s_m(\mathbf{x})\big).
    \label{eq:scan}
\end{equation}
Unlike OctoMap and volumetric fusion~\cite{curlessVolumetricMethodBuilding1996}, we do not fuse these counts into a single occupancy or distance value.
This preserves conflicting information across rays, \eg, a surface reported by one ray that other rays pass through.
Voxels that no ray reaches, \ie, with $h = m = 0$, stay empty, which lets the teacher distinguish observed free space from the unobserved space.
A sparse encoder $E_{\mathrm{scan}}$ with the architecture of $E$ (\cref{sec:lifting}) reduces this volume to the latent grid.
Its output $\mathbf{c}_{\mathrm{scan}} = E_{\mathrm{scan}}(\mathbf{g})$ is injected in the same way as $\mathbf{c}_{\mathrm{img}}$, through its own zero-initialized linear layers.

\paragraph{Teacher training.}
Training the teacher requires scans that are paired with complete geometry, which only synthetic scenes can provide.
We therefore simulate the capture process on them by rendering views and scanning each scene from several stations.
We augment the simulated scans with various degradations, including ghost returns, point density variations, and range noise.
We aim to keep the magnitudes of these augmentations mild, as a teacher that learns to generally distrust the scan no longer reproduces its detail.

\paragraph{Real-world targets.}
We apply the teacher to real-world chunks whose scan is sufficiently complete and consistent, and sample a completion $\hat{\mathbf{z}} \sim \Phi_{\mathrm{T}}(\mathcal{I}, \mathcal{S})$.
Observed and unobserved regions are entangled in the latent space, so the observations cannot be enforced explicitly, \eg, by replacing observed regions during sampling~\cite{lugmayrRepaintInpaintingUsing2022}.
Instead, we rely on the scan conditioning and verify its effect for every chunk, discarding completions that disagree with the scan on the observed surface.
We decode the remaining completions, fill the small holes left in their meshes, and encode them again, which gives the targets of both student stages.
The student is then trained jointly on real-world chunks with these targets and on synthetic chunks with their ground-truth latents $\mathbf{z}$.
As all targets are complete, it uses the standard flow matching objective without any masking.

\subsection{Joint PBR and Baked RGB Texturing}
\label{sec:texture}
The texture stage of TRELLIS.2 generates PBR materials conditioned on the shape latent, and only synthetic data provides targets for them.
Real-world captures instead observe colors under the lighting of the scene.
To supervise appearance on real-world data, we let the texture model generate an RGB texture with baked-in lighting alongside the materials.

\paragraph{Joint generation.}
We encode the materials and the RGB texture separately with the frozen texture VAE of TRELLIS.2, which yields two token sets $\mathbf{z}^{\mathrm{pbr}}$ and $\mathbf{z}^{\mathrm{rgb}}$.
For the RGB texture, the color takes the place of the base color, and the remaining material channels are set to constants.
The two sets are concatenated into one sequence and denoised jointly with a shared timestep, so that every token attends to both sets.
A learned type embedding, initialized to zero, is added to the RGB tokens to tell the sets apart.

\paragraph{Color conditioning.}
Although our lifting increases the resolution of the image features $\mathbf{c}_{\mathrm{img}}$ (\cref{sec:lifting}), it remains far below the resolution at which the texture VAE encodes and decodes.
We therefore add a second condition that carries the observed colors at this resolution.
We project the input views onto the geometry and encode the resulting partial RGB texture with the frozen texture VAE, which yields the latents $\mathbf{c}_{\mathrm{tex}}$.
Voxels that no input view observes carry no color and are marked as unobserved.
The VAE is trained to preserve exactly this detail, and its latents lie in the same space as the generated tokens.
Both conditions are injected through zero-initialized linear layers with separate weights for material and RGB tokens.

\paragraph{Targets and training.}
Material targets exist only for synthetic scenes and cover all occupied voxels $\mathcal{O}$.
RGB targets are projected from all available images of a scene and therefore cover only the voxels $\mathcal{O}_{\mathrm{obs}} \subseteq \mathcal{O}$ that these images observe.
A training sample accordingly carries material tokens on $\mathcal{O}$ and RGB tokens on $\mathcal{O}_{\mathrm{obs}}$.
For real-world scenes, we project the captured images onto the geometry completed by the teacher (\cref{sec:realdata}).
We compare every image to the colors projected from the other images, discard images that disagree, and keep only chunks with high remaining agreement.
Real-world samples carry RGB tokens only.
To keep the model from associating such samples with real-world scenes, we also drop the material tokens of synthetic samples at random.
At inference, both token sets are generated jointly on all voxels of the reconstructed geometry.

\subsection{Scene-Level Generation}
\label{sec:scene}
All models introduced above operate on single chunks.
We therefore need to specify how chunks are sampled from scenes for training and how they are merged at inference.

\paragraph{Metric chunks.}
GenRecon scales its chunks to the height of the scene, so the metric size of a voxel differs between scenes.
We instead fix the edge of our cubic chunks to $L = 3$\,m, which keeps the latent resolution constant in metric units, and cover tall or multi-level spaces by stacking chunks vertically.
Training chunks are drawn with a random offset and rotation about the vertical axis, so that floors, ceilings, and walls appear at every position within a chunk.
The occupancy stage additionally sees a small share of empty chunks, so that it learns to predict empty space.

\paragraph{Inference.}
We arrange the chunks on a regular 3D lattice that is fitted to sparse structure-from-motion points of the input views and rotated about the vertical axis to minimize its footprint, with neighboring chunks overlapping by $L/4$.
Every chunk receives up to 16 of the views that observe it, selected greedily for maximal angular spread.
As in GenRecon, all chunks of a stage are denoised jointly and combined in their overlaps after every solver step.
Instead of averaging the overlapping chunks uniformly, we weight each chunk with a linear falloff towards its boundaries.
Additionally, in the last steps of the shape stage, we resample steps as in RePaint~\cite{lugmayrRepaintInpaintingUsing2022}, which lets neighboring chunks settle on a common surface in their overlaps.

\section{Experiments}
\label{sec:experiments}
We evaluate scene reconstruction from posed images, texturing, and the completion of real-world scans by our teacher, and ablate our main design choices.
The supplementary material provides further details on the data (\cref{sec:supp_data}), the training and its cost (\cref{sec:supp_training}), the inference and its cost (\cref{sec:supp_inference}), the evaluation (\cref{sec:supp_eval}), and the baselines (\cref{sec:supp_baselines}).

\begin{table*}[t]
\centering
\caption{Scene reconstruction from 32 posed views on held-out scenes of ScanNet++ and on the unseen datasets Replica and MuSHRoom. Ours (512) uses the shape stage trained at 512. Results in italics come from methods trained on the evaluated scenes and are excluded from the ranking. The best, second, and third results are marked in red, orange, and yellow. CD in cm, F-score at 2, 5, and 10\,cm and NC in \%.}
\label{tab:main}
\small
\setlength{\tabcolsep}{2pt}
\begin{tabular}{@{}lccccccccccccccc@{}}
\toprule
& \multicolumn{5}{c}{ScanNet++} & \multicolumn{5}{c}{Replica} & \multicolumn{5}{c}{MuSHRoom} \\
\cmidrule(lr){2-6} \cmidrule(lr){7-11} \cmidrule(lr){12-16}
Method & CD $\downarrow$ & F@2 $\uparrow$ & F@5 $\uparrow$ & F@10 $\uparrow$ & NC $\uparrow$ & CD $\downarrow$ & F@2 $\uparrow$ & F@5 $\uparrow$ & F@10 $\uparrow$ & NC $\uparrow$ & CD $\downarrow$ & F@2 $\uparrow$ & F@5 $\uparrow$ & F@10 $\uparrow$ & NC $\uparrow$ \\
\midrule
2DGS~\cite{huang2DGaussianSplatting2024b} & 11.43 & 31.5 & 53.4 & 69.5 & 63.5 & 10.49 & \cellcolor{yellow!45}39.6 & 53.0 & 65.7 & 70.2 & 40.87 & 5.6 & 14.2 & 23.9 & 29.1 \\
Murre~\cite{guoMultiviewReconstructionSfmguided2025} & 10.95 & 22.9 & 49.3 & 70.0 & 64.8 & 5.30 & \cellcolor{yellow!45}39.6 & 68.9 & 86.2 & 80.7 & 26.73 & 11.1 & 28.3 & 45.1 & 49.7 \\
MapAnything~\cite{keethaMapanythingUniversalFeedforward2026} & \textit{4.07} & \textit{61.4} & \textit{86.4} & \textit{93.9} & \textit{82.4} & \cellcolor{yellow!45}3.92 & 35.8 & \cellcolor{yellow!45}74.9 & \cellcolor{yellow!45}93.2 & \cellcolor{yellow!45}89.3 & 13.93 & 11.4 & 35.1 & 64.2 & 68.6 \\
DA3~\cite{linDepthAnything32025a} & 4.80 & \cellcolor{yellow!45}55.1 & \cellcolor{yellow!45}82.5 & \cellcolor{yellow!45}93.0 & 83.0 & \textit{1.10} & \textit{93.0} & \textit{97.9} & \textit{99.0} & \textit{94.7} & 9.94 & \cellcolor{yellow!45}37.3 & \cellcolor{yellow!45}67.9 & 79.3 & 74.2 \\
GenRecon~\cite{schmidGenReconBridgingGenerative2026} & \cellcolor{yellow!45}4.32 & 42.5 & 78.5 & 92.6 & \cellcolor{yellow!45}85.0 & 8.86 & 30.6 & 63.1 & 81.1 & 85.1 & \cellcolor{yellow!45}7.42 & 28.7 & 61.0 & \cellcolor{yellow!45}81.9 & \cellcolor{yellow!45}77.2 \\
\midrule
Ours (512) & \cellcolor{orange!35}2.81 & \cellcolor{orange!35}73.4 & \cellcolor{red!35}94.1 & \cellcolor{red!35}97.4 & \cellcolor{orange!35}88.9 & \cellcolor{orange!35}1.41 & \cellcolor{orange!35}81.2 & \cellcolor{orange!35}97.5 & \cellcolor{red!35}99.5 & \cellcolor{orange!35}93.9 & \cellcolor{red!35}3.53 & \cellcolor{orange!35}54.1 & \cellcolor{orange!35}86.4 & \cellcolor{red!35}94.5 & \cellcolor{orange!35}82.6 \\
Ours & \cellcolor{red!35}2.74 & \cellcolor{red!35}76.1 & \cellcolor{red!35}94.1 & \cellcolor{red!35}97.4 & \cellcolor{red!35}89.1 & \cellcolor{red!35}1.27 & \cellcolor{red!35}85.2 & \cellcolor{red!35}98.2 & \cellcolor{red!35}99.5 & \cellcolor{red!35}94.5 & \cellcolor{orange!35}3.55 & \cellcolor{red!35}54.8 & \cellcolor{red!35}86.6 & \cellcolor{red!35}94.5 & \cellcolor{red!35}82.9 \\
\bottomrule
\end{tabular}
\end{table*}

\subsection{Experimental Setup}
\label{sec:exp_setup}

\paragraph{Datasets.}
We train on synthetic and real-world indoor scenes.
The synthetic scenes come from Physicl~\cite{liuPhysiclScenesArtistcreated2026} and SAGE~\cite{xiaSAGEScalableAgentic2026} and have complete ground truth, from which we simulate laser scans and render views.
The real-world scenes come from ScanNet++~\cite{yeshwanthScannetHighfidelityDataset2023a} and ARKitScenes~\cite{baruchARKitScenesDiverseRealWorld2022}, which both provide the individual laser scan of every scanner station.
For ARKitScenes, we use the images of SceneFun3D~\cite{delitzasScenefun3dFinegrainedFunctionality2024}, whose poses are registered to the laser scans.
In total, we train on 368k chunks from 10.4k synthetic scenes and 40k chunks from 1.1k real-world scenes.
The texture stage is trained only on Physicl and the real-world datasets.
We evaluate on validation scenes of ScanNet++, which match the domain of our real-world training data, and on Replica~\cite{straubReplicaDatasetDigital2019} and MuSHRoom~\cite{renMushroomMultisensorHybrid2024} as unseen datasets.

\paragraph{Metrics.}
As real-world ground truth is incomplete, we score geometry only where the capture observed the scene.
We cast the rays of the capture through the predicted mesh and compare the first hit of every ray to its return, \ie, the surface point that the ray observed.
This penalizes surface in observed free space and missing observed surface, but not geometry that the capture never saw.
On ScanNet++, we use the rays of the laser stations.
Replica and MuSHRoom provide only a mesh, so we use the rays of their cameras with the first hits on this mesh as returns.
We report Chamfer distance (CD), F-score at 2\,cm, 5\,cm, and 10\,cm, and normal consistency (NC).
All metrics are computed on the raw meshes as decoded by our model.
For the figures, we fill the small holes and thin cracks of the meshes (\cref{sec:supp_inference}).

\paragraph{Baselines.}
We compare against per-scene optimization with 2DGS~\cite{huang2DGaussianSplatting2024b}, feed-forward depth prediction with Depth Anything 3 (DA3)~\cite{linDepthAnything32025a} and MapAnything~\cite{keethaMapanythingUniversalFeedforward2026}, diffusion-based depth prediction with Murre~\cite{guoMultiviewReconstructionSfmguided2025}, and generative reconstruction with GenRecon~\cite{schmidGenReconBridgingGenerative2026}.
Following the protocol of T3lescope~\cite{noguchiT3lescopeArbitraryResolutionHighFidelity2026}, all methods receive the same 32 input views per scene with ground-truth poses and intrinsics, and all depth predictions are meshed by one shared TSDF fusion.
MapAnything is trained on our ScanNet++ evaluation scenes and DA3 on Replica, which we mark in the results.


\subsection{Scene Reconstruction on Real-World Data}
\label{sec:exp_main}

\begin{figure*}[t]
\centering
\includegraphics[width=\textwidth]{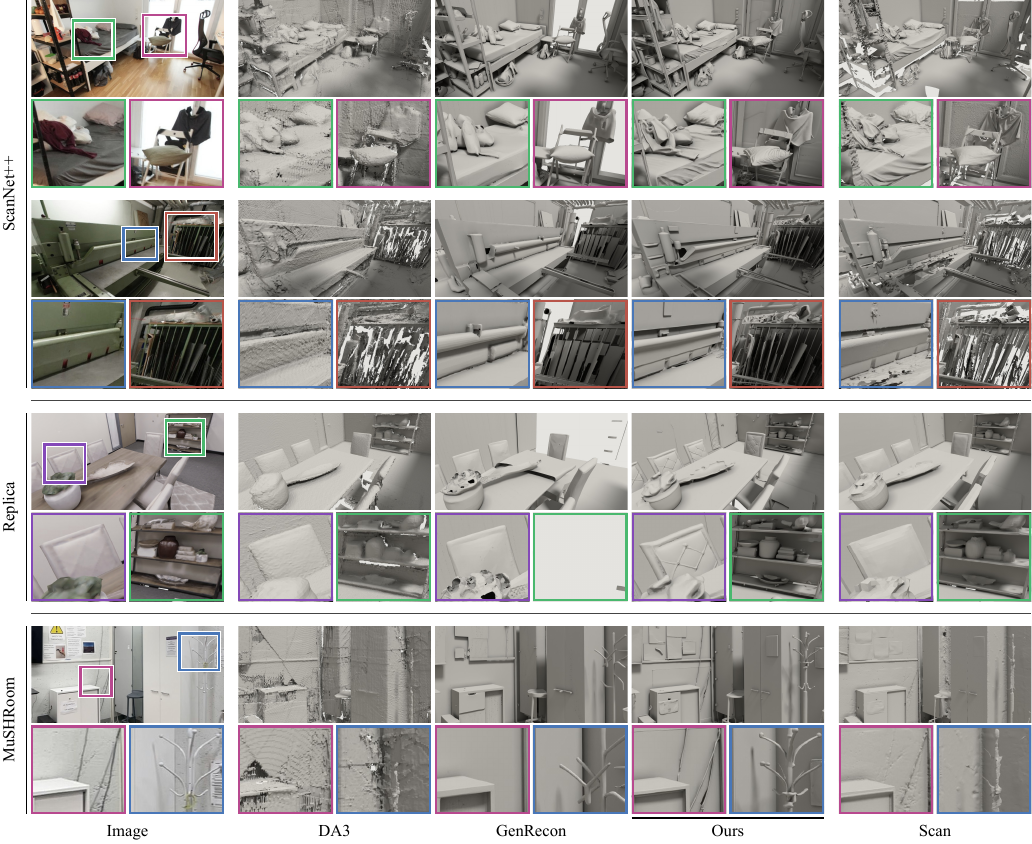}
\caption{Scene reconstruction from 32 posed views. Every scene is shown with two close-ups of the marked regions. Scan is the mesh provided with the dataset, and pale regions are missing or unobserved.}
\label{fig:main_qual}
\end{figure*}

\cref{tab:main} compares scene reconstruction from 32 posed views.
On ScanNet++ and MuSHRoom, our model outperforms all baselines in every metric.
On Replica, DA3 is trained on the evaluated scenes and is more accurate at 2\,cm, while our model matches it at 5\,cm and 10\,cm and surpasses all other baselines by a wide margin.
Comparing our two models, the higher resolution mainly improves the F-score at 2\,cm and leaves the coarser thresholds nearly unchanged, which is intuitive for a finer grid that adds detail but does not change the overall structure.
\cref{fig:main_qual} shows that the surfaces of DA3 are noisy and break apart at thin structures, whereas GenRecon produces clean surfaces but replaces fine detail with generic shapes and misses entire objects.
Our model combines clean surfaces with the detail of the input views and recovers thin structures such as the coat rack in the MuSHRoom scene.
In several places, its surfaces are even more complete than the scan provided with the dataset.


\subsection{Texturing}
\label{sec:exp_texture}

\begin{table}[t]
\centering
\caption{Texturing on the teacher geometry at 249 held-out views of 25 ScanNet++ validation scenes. Fidelity, Material, and Realism give the share of pairwise comparisons that a method wins against the other two. KID is scaled by $10^3$. PSNR is set in italics and not ranked, as it depends directly on the lighting.}
\label{tab:texture_eval}
\small
\setlength{\tabcolsep}{3pt}
\begin{tabular}{@{}lccccc@{}}
\toprule
& \multicolumn{3}{c}{VLM Preference (\%)} & \multicolumn{2}{c}{Image Metrics} \\
\cmidrule(lr){2-4} \cmidrule(lr){5-6}
Method & Fidelity$\uparrow$ & Material$\uparrow$ & Realism$\uparrow$ & KID$\downarrow$ & PSNR$\uparrow$ \\
\midrule
GenRecon~\cite{schmidGenReconBridgingGenerative2026} & 7 & 7 & 31 & 12.5 & \textit{18.1} \\
Ours (PBR) & 54 & 54 & 52 & 10.4 & \textit{19.4} \\
Ours (RGB) & \cellcolor{red!35}90 & \cellcolor{red!35}89 & \cellcolor{red!35}67 & \cellcolor{red!35}9.1 & \textit{23.3} \\
\bottomrule
\end{tabular}
\end{table}

We evaluate whether our RGB texture is closer to real captures than materials that are rendered under estimated lighting.
All methods texture the same geometry, the teacher completions of ScanNet++ validation scenes, and are rendered at held-out camera poses, so that every render has a captured photo as reference.
The materials of our model and of GenRecon are rendered under lighting that we fit to the input photos of each scene.
A vision-language model (VLM), Qwen3-VL-32B~\cite{baiQwen3VLTechnicalReport2025}, compares the renders of two methods at the same view.
We specify the exact prompts used as well as our process to validate them in \cref{sec:supp_texture}.
Fidelity asks which render is closer to the photo, material asks the same while explicitly saying to ignore lighting, and realism asks which image shows fewer render characteristics.
We report the share of comparisons that each method wins and the Kernel Inception Distance (KID)~\cite{binkowskiDemystifyingMmdGans2018} to the photos.
We also list the PSNR but do not rank by it, as it depends directly on the lighting.

\begin{figure*}[t]
\centering
\includegraphics[width=\textwidth]{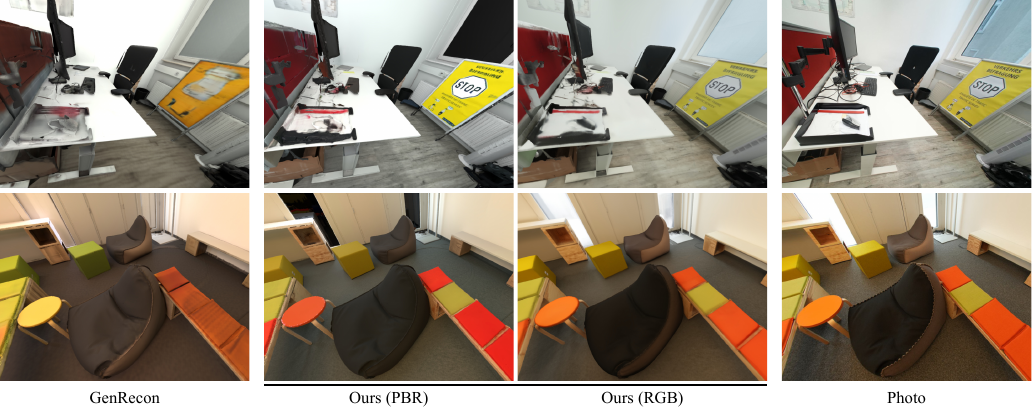}
\caption{Texturing on the teacher geometry at held-out views. The materials of GenRecon and of our model are rendered under lighting fitted to the input photos. Our RGB texture is rendered as generated.}
\label{fig:texture}
\end{figure*}

The RGB texture wins about 90\,\% of its comparisons in fidelity and material, and the KID agrees with this ranking (\cref{tab:texture_eval}).
Our materials are, in turn, preferred over those of GenRecon in every criterion.
Realism is the closest criterion, as the RGB texture can be softer than the relit materials.
\cref{fig:texture} shows that our method reconstructs high-fidelity textures in both outputs and that the RGB output represents the scene lighting faithfully.


\subsection{Completing Real-World Scans}
\label{sec:exp_teacher}

\begin{table}[t]
\centering
\small
\setlength{\tabcolsep}{4pt}
\caption{Scan completion on 24 ScanNet++ scenes from one laser station per scene. F-score at 5\,cm in \%. Known is the surface observed by the input station, and the unknown surface is split by its distance to the nearest input return. NKSR reconstructs no valid surface beyond 0.5\,m. +~Images additionally receives all images of the scene and is set in italics, as the baselines have no such input.}
\label{tab:scan_completion}
\begin{tabular}{@{}lcccc@{}}
\toprule
Method & Known & 0--0.5\,m & 0.5--1\,m & 1--2\,m \\
\midrule
NKSR~\cite{huangNeuralKernelSurface2023} & \cellcolor{red!35}99.6 & 65.0 & -- & -- \\
Seen2Scene~\cite{mengSeen2SceneCompletingRealistic2026} & 96.8 & 76.1 & 45.2 & 28.8 \\
\midrule
Teacher & 99.3 & \cellcolor{red!35}85.5 & \cellcolor{red!35}60.4 & \cellcolor{red!35}37.1 \\
\textit{+ Images} & \textit{98.9} & \textit{93.3} & \textit{92.1} & \textit{87.3} \\
\bottomrule
\end{tabular}
\end{table}

The quality of our real-world targets depends on how well the teacher completes scans, which we evaluate against NKSR~\cite{huangNeuralKernelSurface2023} and Seen2Scene~\cite{mengSeen2SceneCompletingRealistic2026} (\cref{tab:scan_completion}).
Following Seen2Scene, the input is the first 10\,\% of the laser stations of a scene, which is always a single station for our scenes, and all stations serve as reference.
We evaluate on the first 25 ScanNet++ scenes of the test split of Seen2Scene, excluding one on which its released code fails.
Our teacher has not seen these scenes either, as it is trained on synthetic scenes only.
We report the F-score at 5\,cm separately for the surface that the input station observes (known) and the surface that only the remaining stations observe (unknown), which we split by its distance to the nearest input return.

\begin{figure}[t]
\centering
\includegraphics[width=\linewidth]{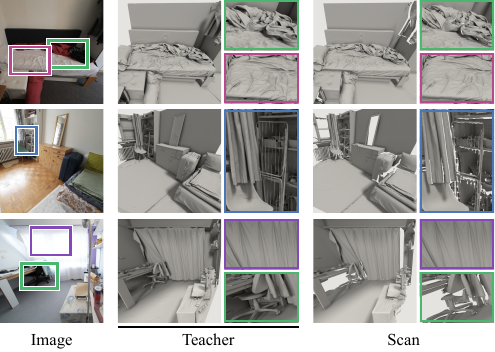}
\caption{Teacher completions of ScanNet++ scenes from all stations and images. Compared to the scan, the teacher retains fine surface detail (top), recovers thin structures (middle), and completes missing regions (bottom).}
\label{fig:teacher}
\end{figure}

\begin{table}[t]
\centering
\caption{Ablation on ScanNet++ in the setting of \cref{tab:main}. Base uses GenRecon-style lifting at matched capacity and is trained on synthetic data only, at 512. Teacher targets adds real-world chunks to the training data. 512 and 1024 denote the resolution of the shape stage. All models at 24k iterations. CD in cm, F-score in \%.}
\label{tab:ablation}
\small
\setlength{\tabcolsep}{3pt}
\begin{tabular}{@{}lcccccc@{}}
\toprule
& \multicolumn{3}{c}{512} & \multicolumn{3}{c}{1024} \\
\cmidrule(lr){2-4} \cmidrule(lr){5-7}
Variant & CD$\downarrow$ & F@2$\uparrow$ & F@5$\uparrow$ & CD$\downarrow$ & F@2$\uparrow$ & F@5$\uparrow$ \\
\midrule
Base & 4.37 & 48.5 & 84.7 & -- & -- & -- \\
+ Fine lifting & 3.50 & 61.9 & 89.8 & 3.30 & 67.2 & 90.8 \\
+ Teacher targets & \cellcolor{red!35}3.26 & \cellcolor{red!35}63.1 & \cellcolor{red!35}91.6 & \cellcolor{red!35}3.05 & \cellcolor{red!35}69.6 & \cellcolor{red!35}92.6 \\
\bottomrule
\end{tabular}
\end{table}

From the scan alone, our teacher stays faithful to the known surface and completes the unknown surface more accurately than both baselines at every distance.
This holds although the teacher is trained to use images and encounters scan-only inputs only when the images are dropped for guidance~\cite{hoClassifierFreeDiffusionGuidance2022, brooksInstructpix2pixLearningFollow2023}, \ie, in a small share of its training samples.
Conditioning it on the images of the scene as well improves the unknown surface considerably, most of all far from the input station, since the images observe much of what this station does not.
\cref{sec:supp_scan_completion} provides further results and qualitative examples.
When generating targets, the teacher has access to all stations and all images of a scene.
Each chunk is conditioned on up to 16 of these images that observe it from the most diverse directions (\cref{sec:supp_data}).
We show this setting qualitatively in \cref{fig:teacher}.


\subsection{Ablations}
\label{sec:exp_ablation}
We ablate our contributions on ScanNet++ in the setting of \cref{tab:main}, with all variants compared at 24k iterations (\cref{tab:ablation}).
The base model uses GenRecon-style lifting (\cref{sec:prelim}), with model capacity, chunking, and synthetic training data matched to ours.
Our lifting (\cref{sec:lifting}) greatly increases the amount of detail, which shows most clearly in the F-score at 2\,cm.
Adding real-world chunks with teacher targets (\cref{sec:realdata}) to the training data improves every metric further at both resolutions.
Unlike the lifting, this gain is spread evenly across the thresholds, which indicates surfaces that are more accurate overall and not only finer.
As the model and its training are otherwise identical, this difference stems from the real-world data alone.

\subsection{Limitations}
\label{sec:exp_limitations}
Our materials are still learned from synthetic data only, as real-world captures provide no material targets.
The RGB targets can be blurred by slight misalignments of the backprojected images.
The teacher cannot recover from major structured errors in real scans, and filtering does not identify all such cases.
As all models operate on single chunks, scene-level inference can suffer from inconsistencies (see \cref{sec:supp_locality}).

\section{Conclusion}
\label{sec:conclusion}

We presented \methodName{}, a generative model that reconstructs indoor scenes from posed images and learns from real-world data.
A teacher trained on synthetic scenes completes real-world scans, and its completions supervise a student that needs only images.
A single texture model generates an RGB texture alongside PBR materials, which extends this supervision from geometry to appearance.
Together with a finer lifting of the image features, this let \methodName{} outperform prior reconstruction methods on real-world scenes, including datasets it was not trained on.
As our approach turns captures with scans and images into complete training data automatically, we expect generative reconstruction to improve further as more real-world data becomes available.

\section*{Acknowledgments}
This work was supported through the Bavarian AI Foundation Model Initiative, funded by the Bavarian State Ministry of Science and the Arts (StMWK).
Nicolas von Lützow was supported by the Munich Data Science Institute (MDSI) focus topic Understanding Existing Structures in Building Planning (USP), and Katharina Schmid is a doctoral fellow at the MDSI.
This work was further supported by the ERC Consolidator Grant Gen3D (101171131).
We thank Angela Dai for the video voiceover.

{
    \small
    \bibliographystyle{ieeenat_fullname}
    \bibliography{main, custom}
}

\clearpage
\maketitlesupplementary
\appendix

\section{Architecture Details}
\label{sec:supp_arch}

\paragraph{Lifting.}
\cref{tab:supp_encoders} lists the lifting encoder of every stage.
The encoders of the three stages share one design, and the texture stage samples a feature map of twice the resolution with a wider encoder.
A linear layer first maps the image features, \ie, the DINOv3~\cite{simeoniDINOv32025a} patch features concatenated with their NAF~\cite{chambonNafZeroshotFeature2026} upsampling, from $2 \times 1024$ channels to the width of the encoder.
Every sub-cell of the fine grid is projected into all views of the chunk and samples a feature in each view that contains it.
To each sample, we append the unit direction from the sub-cell to the camera and the logarithm of the size of its footprint in the feature map, \ie, its metric size times the focal length divided by its depth, four channels in total.
Both are invariant to a joint translation of the chunk and its cameras.
The samples of a sub-cell are merged as in IBRNet~\cite{wangIbrnetLearningMultiview2021}.
Each sample is concatenated with the mean and the variance over all samples of its sub-cell, from which one MLP predicts a feature and a second one a weight that is normalized over the views with a softmax.
The weighted sum of these features is added to the mean of the samples, and the last layer of the feature MLP is initialized to zero, so that training starts from a plain average over the views.
We append two coverage channels, whether any view observes the sub-cell and the share of views that do, and reduce the volume to the latent grid.
Every level of this reduction applies two ConvNeXt~\cite{liuConvnet2020s2022} blocks and one space-to-channel downsampling that doubles the width.
The encoder of the occupancy stage is dense, and those of the shape and texture stages are sparse.

\paragraph{Scan encoder.}
The scan encoder follows the same design on a sparse grid that holds all cells with a return or a passing ray, and ends in two further ConvNeXt blocks at the latent grid.
The returns $h(\mathbf{x})$ of \cref{eq:scan} comprise both the number of returns that end in a cell and their position, \ie, their mean offset from the cell center, which locates the surface below the resolution of the grid.
The offset is encoded with four sinusoidal frequency bands, and all counts are log-scaled.
The teacher of the occupancy stage reads a single grid of $64^3$ cells.
The teacher of the shape stage reads the returns on a grid of $512^3$ cells.
The free-space counts and the numbers of stations lie on a coarser grid of $128^3$ cells and join the encoder at this resolution.

\paragraph{Texture model.}
The material and RGB tokens of a voxel share its position embedding, and a learned embedding that is initialized to zero is added to the RGB tokens.
The linear layers that inject $\mathbf{c}_{\mathrm{img}}$ and $\mathbf{c}_{\mathrm{tex}}$ into the transformer blocks have separate weights for the two token types.
For the color condition, we determine the visibility of the fine voxels of the geometry in every input view with a depth buffer and a tolerance of 1.2\,cm.
The color of a voxel is the average over the views that observe it, weighted by $|\cos\theta| / z^2$ for the angle $\theta$ between its normal and the viewing ray and its depth $z$.
Views with $|\cos\theta| \leq 0.1$ and pixels at depth edges are left out.
The resulting partial texture is encoded with the frozen texture VAE, with the remaining material channels set to a metallic value of 0, a roughness of 1, and an opacity of 1.

\begin{table*}[!t]
\centering
\small
\setlength{\tabcolsep}{8pt}
\caption{Conditioning encoders. Grids refer to one 3\,m chunk. Input gives the channels per sample of the lifting encoders, \ie, the patch features, their upsampling, and the camera channels, and the channels per cell of the scan encoders. 2D feature map gives the resolution of the feature map in image space from which the samples are taken, along the short image side. The factor $r$ is the ratio between the fine and the latent grid. Channels gives the width at the fine grid and at the latent grid. For the lifting encoders, the first is also the width of the aggregation across views. The free-space grid of the shape teacher joins its returns at $128^3$.}
\label{tab:supp_encoders}
\begin{tabular}{@{}lllccll@{}}
\toprule
Model & Type & Input & 2D feature map & $r$ & 3D grid, fine $\to$ latent & Channels \\
\midrule
\multicolumn{7}{@{}l}{\textit{Lifting encoder $E$}} \\
Occupancy & dense & $2 \times 1024 + 4$ & 128 & 4 & $64^3 \to 16^3$ & $256 \to 1024$ \\
Shape (512) & sparse & $2 \times 1024 + 4$ & 128 & 2 & $64^3 \to 32^3$ & $256 \to 512$ \\
Shape (1024) & sparse & $2 \times 1024 + 4$ & 128 & 2 & $128^3 \to 64^3$ & $256 \to 512$ \\
Texture & sparse & $2 \times 1024 + 4$ & 256 & 2 & $128^3 \to 64^3$ & $1024 \to 2048$ \\
\midrule
\multicolumn{7}{@{}l}{\textit{Scan encoder $E_{\mathrm{scan}}$}} \\
Occupancy teacher & sparse & 7 & -- & 4 & $64^3 \to 16^3$ & $128 \to 512$ \\
Shape teacher, returns & sparse & 4 & -- & 8 & $512^3 \to 64^3$ & $64 \to 512$ \\
Shape teacher, free space & sparse & 7 & -- & -- & $128^3$ & 256 \\
\bottomrule
\end{tabular}
\end{table*}

\section{Data Generation}
\label{sec:supp_data}

\paragraph{Simulated capture.}
In every synthetic scene, we place scanner stations on the enclosed floor area, $\sqrt{A}$ stations for a floor area of $A$\,m$^2$, rounded and limited to between 2 and 16.
Most stations stand at a tripod height of about 1.3\,m, and some lower or higher.
A station casts a panorama of $4096 \times 2048$ rays that leaves out a cone of $60^\circ$ below the tripod, and its returns are thinned to one point per 2.5\,mm voxel.
The stations of the real-world scans are thinned in the same way.
For Physicl~\cite{liuPhysiclScenesArtistcreated2026}, we render between 50 and 1000 views per scene at $1024 \times 1024$ pixels, six for every chunk of one lattice over the scene, with a horizontal field of view between $50^\circ$ and $90^\circ$.
The cameras are placed at a random position on the walkable floor.
For SAGE~\cite{xiaSAGEScalableAgentic2026}, the views are generated with the setup of GenRecon~\cite{schmidGenReconBridgingGenerative2026}.

\paragraph{Training chunks.}
We place the 3\,m chunks of every scene on several lattices, each with a new random offset and rotation about the vertical axis. Synthetic scenes get two lattices, keeping at most 64 chunks per scene, and real-world scenes four, keeping at most 128.
\cref{tab:supp_chunks} lists the resulting training set, in which about 10\,\% of the chunks come from real-world scenes.
We also sample some empty chunks for the occupancy stage only, which come out to about 0.5\,\% of the training data.
The shape stage trains on chunks with at least 1024 occupied cells of the $64^3$ occupancy grid.
Views are assigned to chunks as in \cref{sec:supp_inference}.

\begin{table}[!h]
\centering
\small
\caption{Training scenes and chunks per dataset.}
\label{tab:supp_chunks}
\begin{tabular}{@{}lrr@{}}
\toprule
Dataset & Scenes & Chunks \\
\midrule
Physicl & 5{,}631 & 220{,}500 \\
SAGE & 4{,}741 & 147{,}479 \\
\midrule
ScanNet++ & 845 & 34{,}700 \\
ARKitScenes & 283 & 4{,}988 \\
\midrule
Total & 11{,}500 & 407{,}667 \\
\bottomrule
\end{tabular}
\end{table}

\paragraph{Scan augmentations.}
\cref{tab:supp_augment} lists the augmentations of the simulated scans, which drop returns, resample the point density, insert false returns, and displace returns.
We chose their rates and strengths by comparing statistics of the augmented scans, such as the point density over range and the rate of false returns at depth edges, to the scans of ScanNet++~\cite{yeshwanthScannetHighfidelityDataset2023a}.
Each training sample also uses only a random subset of the stations of its chunk, whose size is drawn uniformly between one and all stations.

\begin{table*}[!t]
\centering
\small
\setlength{\tabcolsep}{4pt}
\caption{Scan augmentations of the teachers, applied per station in this order. $U$ and $\log U$ denote uniform and log-uniform draws, $r$ the range of a return from its station, and $\ell \in [0, 255]$ the luma of the surface color. The weight $w$ of a ghost is 1 for mirrors, metal, and screens, 0.5 for glossy and dark specular surfaces, and 0.2 for windows and glass. In 10\,\% of the samples, only the density by range is applied. The free-space counts are updated with every operation.}
\label{tab:supp_augment}
\begin{tabular}{@{}lcl@{}}
\toprule
Augmentation & Prob. & Description \\
\midrule
\multicolumn{3}{@{}l}{\textit{Drop returns}} \\
Specular surfaces & 1 & Roughness below 0.05 and cosine of incidence below $\tau \sim U(0, 1)$ for metals, $U(0, 0.3)$ otherwise \\
Dark surfaces & 1 & Each return with probability $q \cdot \max(0, 1 - \ell / 40)$, $q \sim U(0, 0.8)$ \\
Grazing glass & 0.3 & All returns behind glass hit at more than $\theta \sim U(65^\circ, 85^\circ)$ from its normal \\
Depth edges & 1 & Runs of 5 to 30\,cm along depth steps, started at a share of $0.001 \cdot \log U(0.5, 2)$ of the edge cells \\
\midrule
\multicolumn{3}{@{}l}{\textit{Resample the point density}} \\
Density by range & 0.7 & Point counts times $\mathrm{clip}(r / 1.4\,\mathrm{m}, 1, 2.8) \cdot j$, $j \sim \log U(1.9, 2.3)$ per station \\
Merged thinning & 0.3 & Stations merged and thinned with a 5\,mm voxel, counts times $\mathrm{clip}(r / 2.8\,\mathrm{m}, 1, 2.2)$ \\
\midrule
\multicolumn{3}{@{}l}{\textit{Insert false returns}} \\
Mixed returns & 1 & Depth steps with a gap $g$ of 3\,cm to 1.5\,m, rate $5 \cdot \log U(0.25, 4) \cdot \min(1, (12\,\mathrm{cm} / g)^{2.6})$ per edge point \\
Glass returns & 0.5 & Glass hit within $\theta \sim U(0^\circ, 15^\circ)$ of its normal, other glass hits with probability $q \sim U(0, 0.1)$ \\
Specular ghosts & 0.5 & Mirrored patches of at least 10\,cm, up to 1.5\,m behind the reflector, with probability $0.015 \cdot U(0.3, 3) \cdot w$ \\
\midrule
\multicolumn{3}{@{}l}{\textit{Displace returns}} \\
Surface offsets & 0.6 & About 100 patches per 10\,m$^2$, extent $\log U(1, 40)$\,cm, shifted along the ray by $\pm \log U(1, 10)$\,cm \\
Range noise & 1 & Along the ray with $\sigma = \sigma_0 (\ell / 128)^{-0.35}$, $\sigma_0 \sim \log U(0.3, 1.5)$\,mm, 1.5\,\% outliers at 4 to 7\,$\sigma$ \\
Station pose & 0.5 & Translation with $\sigma_t \sim U(0, 2)$\,mm, rotation with $\sigma_r \sim U(0^\circ, 0.05^\circ)$, 1\,\% shifted by 3 to 10\,cm \\
\bottomrule
\end{tabular}
\end{table*}

\paragraph{Real-world data checks.}
A real-world chunk is only used if its scan is reliable.
We first register every station against the other stations of its scene and exclude stations that deviate by more than $0.2^\circ$ or 1\,cm. Scenes with fewer than two remaining stations are dropped.
A chunk is then kept if it meets three conditions. At least 85\,\% of the boundary of its scanned free space must be measured surface, as opposed to space that no station observed. At most 8\,\% of its scanned cells may hold returns that lie in space at least two other stations observed as empty and that no station confirms. At least two images must observe it.
On ARKitScenes~\cite{baruchARKitScenesDiverseRealWorld2022}, we additionally discard images whose pose disagrees with the laser scan.
These checks keep 78\,\% of the chunks on ScanNet++ and 23\,\% on ARKitScenes, with most dropped chunks following from the constraint on observed surfaces.

\paragraph{Teacher targets.}
For every real-world chunk that passes these checks, the teacher runs a completion with the sampling settings of \cref{sec:supp_inference}.
From all images, up to 16 views are selected for the chunk as in \cref{sec:supp_inference}.
We decode the completion at 1024, fill holes with a perimeter of up to 20\,cm (\cref{sec:supp_inference}), and encode the result again.
A chunk is discarded if the F-score at 10\,cm of the completion against the returns of its scan is below 90\,\%.
This discards a further 1\,\% of the chunks on ScanNet++ and 3\,\% on ARKitScenes.

\paragraph{RGB targets.}
We project every image that observes a chunk onto the completed geometry at the resolution of the texture VAE.
We verify each image against the other images of the chunk, after fitting one exposure gain per channel.
Images with similar poses are not used for this, as they could pass an image that is only locally consistent.
We drop an image if it disagrees with the other images, needs an extreme gain, or fits clearly better after a shift of a few pixels, which indicates a pose error.
The target is the average of the remaining images, and a chunk is kept if these images come from at least two distinct poses, agree with the target at a PSNR of at least 23\,dB, and are locally inconsistent on at most 8\,\% of their area.
This holds for 68\,\% of the chunks on ScanNet++ and 53\,\% on ARKitScenes, on which the texture stage is trained.
Anonymized pixels contribute no color.
The remaining material channels are set as for the color condition (\cref{sec:supp_arch}) before encoding.

\section{Training Details}
\label{sec:supp_training}

\begin{table*}[!t]
\centering
\small
\setlength{\tabcolsep}{5pt}
\caption{Training setup per model. Syn. denotes Physicl and SAGE, real ScanNet++ and ARKitScenes. Dropping lists the share of samples without the images, without the second condition, and without both. GPU hours refer to NVIDIA H200 GPUs.}
\label{tab:supp_models}
\begin{tabular}{@{}lllllllll@{}}
\toprule
Model & Conditions & Adaptation & Data & Batch & Iterations & Timesteps & Dropping (\%) & GPU hours \\
\midrule
Occupancy teacher & images, scan & full & syn. & 64 & 110k & logit-normal & 5 / 5 / 5 & 2.0k \\
Shape teacher (1024) & images, scan & LoRA & syn. & 32 & 65k & uniform & 5 / 5 / 5 & 2.1k \\
\midrule
Occupancy student & images & full & syn., real & 64 & 162k & logit-normal & 10 & 1.9k \\
Shape student (512) & images & LoRA & syn., real & 32 & 102k & uniform & 10 & 0.7k \\
Shape student (1024) & images & LoRA & syn., real & 32 & 102k & uniform & 10 & 1.7k \\
\midrule
Texture & images, colors & LoRA & Physicl, real & 64 & 40k & uniform & 5 / 5 / 5 & 3.1k \\
\bottomrule
\end{tabular}
\end{table*}

All models are initialized from TRELLIS.2~\cite{xiangNativeCompactStructured2026}.
The occupancy stage is fine-tuned fully, and the shape and texture stages are adapted with LoRA~\cite{huLoRALowRankAdaptation2021} of rank 128 and $\alpha = 256$ on their attention and feed-forward layers.
The lifting and scan encoders are trained from scratch.
Input images are resized to a short side of 1024 pixels and encoded with DINOv3 ViT-L/16~\cite{simeoniDINOv32025a}.
We upsample the features with NAF~\cite{chambonNafZeroshotFeature2026} by a factor of 2 for the geometry stages and 4 for the texture stage, and set the lifting factor to $r=4$ in the occupancy stage and $r=2$ in the shape and texture stages.
During training, each chunk is conditioned on 1 to 16 views.
We train the shape stage at resolutions of 512 and 1024 as two separate models, each initialized from the TRELLIS.2 model of its resolution, and use the latter unless stated otherwise.
\cref{tab:supp_models} lists the setup of every model.
For classifier-free guidance~\cite{hoClassifierFreeDiffusionGuidance2022}, the models with two conditions drop the images, the second condition, or both, each in 5\,\% of the samples, and the students drop the images in 10\,\%.
Real-world samples of the texture stage carry no material tokens (\cref{sec:texture}), so we also drop the material tokens of 30\,\% of the synthetic samples, which keeps the model from associating such samples with real-world scenes.

\paragraph{Optimization.}
All models are trained with AdamW~\cite{loshchilovDecoupledWeightDecay2019a} ($\beta_1 = 0.9$, $\beta_2 = 0.95$) and a linear warm-up over 2k iterations, after which the learning rate stays constant.
The learning rate is $3 \cdot 10^{-5}$ for the pretrained and LoRA weights and $10^{-4}$ for newly added layers.
The weight decay follows GenRecon, with 0.01 on fully trained layers, 0.1 on those of the texture stage, and none on LoRA weights, biases, and normalization layers.
Gradients are clipped at a norm of 1 and adaptively at the 95th percentile of the recent gradient norms.
We train with mixed precision in bfloat16 and evaluate the exponential moving average of the weights with a decay of 0.9995.
All trainable weights and their average are kept in 32-bit precision, as the small updates of the optimizer and of the average would be rounded away in 16-bit precision.
The timesteps of the occupancy stage follow a logit-normal distribution~\cite{esserScalingRectifiedFlow2024} with mean 1 and standard deviation 1, and those of the shape and texture stages are uniform.

\paragraph{Compute.}
\cref{tab:supp_models} also lists the training cost of every model in GPU hours on NVIDIA H200 GPUs.
Each teacher is trained on 16 GPUs, and the students and the texture stage on 32.
The hours refer to the listed iterations and exclude validation and restarts, which add about 5\,\%.
The two teachers account for about 36\,\% of all hours.
We optimized the implementation for the training of the students, so the cost per iteration of teachers and students is not comparable and does not isolate the cost of the scan condition.
The texture stage is the most expensive model, as it combines the most costly settings: it denoises material and RGB tokens jointly and therefore has the most tokens, works at the resolution of 1024 with the largest upsampling of the image features, and takes the encoded and projected RGB texture as an additional condition.

\section{Scene-Level Inference}
\label{sec:supp_inference}

\paragraph{Chunk lattice.}
We fit the lattice to the points of a structure-from-motion triangulation of the input views at their given poses.
We keep points with a reprojection error of at most 2 pixels that are observed by at least three views and lie within 8\,m of their camera.
Points far from every camera are often outliers that would enlarge the lattice, so we cluster the points with single linkage at 0.5\,m and keep the clusters that come within 2.5\,m of a camera.
The lattice is rotated about the vertical axis so that its footprint is minimal and covers the bounding box of the remaining points and the cameras.
Neighboring chunks are offset by 12 of the 16 cells of the occupancy latent grid, \ie, by $3L/4$.

\paragraph{Conditioning.}
A view can condition a chunk if the chunk covers at least 20\,\% of its image.
From these views, we greedily select up to 16 with maximal angular spread.
A chunk that fewer views observe is conditioned on all valid views.

\paragraph{Sampling.}
\cref{tab:supp_sampling} lists the sampler settings.
The texture stage and the occupancy teacher sample without guidance.
All chunks of a stage are denoised jointly and blended in their overlaps after every step as in MultiDiffusion~\cite{bar-talMultidiffusionFusingDiffusion2023}, with weights that fall off linearly towards the boundary of a chunk.
The guidance rescale~\cite{linCommonDiffusionNoise2024} is computed once over all chunks of the scene instead of per chunk.
In the shape stage, each of the last three steps is run twice with a jump of one step, following RePaint~\cite{lugmayrRepaintInpaintingUsing2022}.

\begin{table}[!h]
\centering
\small
\setlength{\tabcolsep}{4pt}
\caption{Sampling per model with 12 Euler steps. Guidance is applied for $t$ in the given interval~\cite{kynkaanniemiApplyingGuidanceLimited2024}. Models with two conditions list the weight of the images and that of the second condition, which only differ for the shape teacher, following InstructPix2Pix~\cite{brooksInstructpix2pixLearningFollow2023}. The shape student additionally resamples its last three steps as described in the text.}
\label{tab:supp_sampling}
\begin{tabular}{@{}lllcc@{}}
\toprule
Model & Guidance & Interval & Rescale & Time shift \\
\midrule
Occupancy student & 7.5 & $[0.6, 1]$ & 0.7 & 5 \\
Shape student & 7.5 & $[0.6, 1]$ & 0.5 & 3 \\
Texture & 1 and 1 & -- & -- & 3 \\
\midrule
Occupancy teacher & 1 and 1 & -- & -- & 5 \\
Shape teacher & 1 and 3 & $[0.6, 1]$ & 0.5 & 3 \\
\bottomrule
\end{tabular}
\end{table}

\paragraph{Decoding.}
After the last step, the chunks agree in their overlaps, so every stage yields one latent for the whole scene, and no chunks have to be merged afterward.
The occupancy latent is decoded for the whole scene at once.
The shape latent is decoded in groups of neighboring chunks, each with additional context around it, to limit the memory usage during decoding.

\paragraph{Post-processing.}
For texturing and visualization, we post-process the decoded meshes following TRELLIS.2, \ie, we fill their holes and simplify them where needed.
All geometry metrics are computed on the raw meshes.
The meshes of our scenes contain small holes and long thin cracks.
The hole filling of TRELLIS.2 closes holes up to a fixed perimeter, which cannot close both, as a crack is narrow but has a long perimeter, and a larger limit would also close real openings.
We therefore extend it to two steps.
First, holes with a perimeter of up to 20\,cm are closed as in TRELLIS.2.
Second, we triangulate the larger holes and close those that are narrow, \ie, that need only short new edges.
This closes the cracks, while larger openings, \eg, doors and windows, stay open.

\paragraph{Inference cost.}
\cref{tab:supp_runtime} reports the cost of reconstructing a scene from 32 views, averaged over the 25 ScanNet++ scenes of \cref{sec:supp_eval} on one NVIDIA H200.
Geometry and texture are computed in separate steps, as the texture output is optional.
The geometry takes 5 minutes per scene at a shape resolution of 512 and 9 minutes at 1024, including the post-processing.
The texture takes 21 and 47 minutes and thus dominates the runtime.
With the default settings, the GPU memory peaks at 47\,GB on average and at 69\,GB on the largest scene.
The pipeline can trade memory for runtime in most steps.
In the low-memory setting, we sample fewer chunks at once, decode smaller groups, and keep intermediate results in host memory.
The reconstructions remain unchanged up to numerical differences.
The average peak drops to 23\,GB, while the total time increases from 25 to 28 minutes at 512 and from 56 to 106 minutes at 1024.
Individual scenes exceed this average, with peaks of up to 25\,GB at 512 and 33\,GB at 1024.
At 512, the peak occurs in the back-projection of the texture stage and can be reduced further by processing fewer pairs of voxels and views per pass.
The same holds at 1024, except for some scenes whose peak lies in the hole filling.
Its simple implementation keeps the whole mesh on the GPU, which a chunked implementation could avoid.

\begin{table}[!h]
\centering
\small
\setlength{\tabcolsep}{3.5pt}
\caption{Inference cost per scene from 32 views on one NVIDIA H200, averaged over the 25 ScanNet++ scenes, for the geometry (Geo.) and the texture (Tex.). Time includes model loading, and GPU and RAM give the peak GPU and host memory.}
\label{tab:supp_runtime}
\begin{tabular}{@{}llccccccc@{}}
\toprule
& & \multicolumn{3}{c}{Time (min)} & \multicolumn{2}{c}{GPU (GB)} & \multicolumn{2}{c}{RAM (GB)} \\
\cmidrule(lr){3-5} \cmidrule(lr){6-7} \cmidrule(l){8-9}
Shape & Setting & Geo. & Tex. & Total & Geo. & Tex. & Geo. & Tex. \\
\midrule
\multirow{2}{*}{512} & Default & 4.8 & 21 & 25 & 18 & 47 & 17 & 36 \\
& Low mem. & 4.8 & 23 & 28 & 13 & 23 & 17 & 35 \\
\midrule
\multirow{2}{*}{1024} & Default & 9.4 & 47 & 56 & 38 & 47 & 26 & 43 \\
& Low mem. & 9.8 & 96 & 106 & 18 & 23 & 25 & 37 \\
\bottomrule
\end{tabular}
\end{table}

\section{Evaluation Details}
\label{sec:supp_eval}
\paragraph{Scenes and views.}
We evaluate on the first 25 scenes of the ScanNet++ validation split, all 8 Replica scenes, and all 10 MuSHRoom scenes (\cref{tab:supp_evalsets}).
Each scene has one set of 32 input views, selected by farthest-point sampling of the camera centers. 

\paragraph{Rays.}
We represent each real-world capture as rays from its sensor positions to their measured returns (\cref{tab:supp_evalsets}).
On ScanNet++, these are the laser stations, 2 to 15 per scene.
On Replica~\cite{straubReplicaDatasetDigital2019}, they are every 10th depth camera of the trajectory, 200 per scene, with the depth pixels as returns.
MuSHRoom~\cite{renMushroomMultisensorHybrid2024} does not release its scanner positions, so we use the iPhone cameras of its long capture instead. 
For brevity, we refer to these cameras as stations as well.
On MuSHRoom, every second pixel of a camera casts a ray, whose return is its first hit on the laser-scanned mesh.
As this mesh is hole-filled, we keep a return only where the laser point cloud lies within 1\,cm, \ie, on surface that the laser scans measured.
Per station, we keep one ray per 2.3\,cm cell of a scene-wide grid, \ie, $1/128$ of our 3\,m chunk edge, and only inside the scene bounds. On ScanNet++, we additionally drop returns on surfaces that are anonymized or annotated as a scanning artifact or reflection, and returns that the station saw through a window, glass, or mirror, as they would penalize correctly reconstructed windows.
Where several stations measured the same cell, we keep only the ray that faces the surface most directly, \ie, the one with the smallest angle to the normal of the nearest ground-truth face. Every measured surface cell thus counts once, regardless of how many stations observed it.
Without this selection, surfaces seen by many stations, \eg, near the middle of a room, would dominate the metrics over surfaces seen by a single station.
A scene is scored on 248k to 547k rays on average, depending on the dataset.

\paragraph{Scoring.}
Each ray is cast through the predicted mesh, and its first hit inside the scene bounds is what the station would measure on the reconstruction.
Accuracy is the mean distance from each hit to its nearest measured return, completeness is the mean distance from each return to its nearest hit, and the Chamfer distance (CD) is the mean of accuracy and completeness.
Precision (P), recall (R), and F-score (F) apply thresholds of 2, 5, and 10\,cm to these distances.
The measured returns carry no normals, so normal consistency is the only metric that uses the ground-truth mesh. 
We compute it between the hits of the rays on the predicted mesh and their hits on the ground-truth mesh, each with the normal of the face it lies on. 
Following GenRecon~\cite{schmidGenReconBridgingGenerative2026}, normal consistency is the mean absolute cosine between each normal and the normal of its nearest neighbor on the other mesh, in both directions, where pairs farther than 20\,cm apart count as 0.
We denote it as NC, and also show NC$_{\mathrm{all}}$ without this limit.
All metrics are computed per scene and averaged over scenes.

\paragraph{Scan completion.}
Every station of a scene contributes rays, including the held-out ones.
A return is known if its cell holds a return of an input station, and unknown otherwise, \ie, a surface that only the held-out stations observed.
We compute all metrics separately for the known and the unknown returns, where the recall is taken over the returns of a set and the precision over the hits along their rays.

\begin{table}[!h]
\centering
\small
\setlength{\tabcolsep}{4pt}
\caption{Evaluation sets, each with 32 input views per scene. Rays per scene gives the mean number of scored rays and their range across scenes.}
\label{tab:supp_evalsets}
\begin{tabular}{@{}lclcc@{}}
\toprule
& & & \multicolumn{2}{c}{Rays per scene} \\
\cmidrule(l){4-5}
Dataset & Scenes & Rays from & Mean & Range \\
\midrule
ScanNet++ & 25 & laser stations & 343k & 59k--1.06M \\
Replica & 8 & depth cameras & 248k & 120k--379k \\
MuSHRoom & 10 & iPhone cameras & 547k & 246k--1.07M \\
\bottomrule
\end{tabular}
\end{table}

\section{Baseline Details}
\label{sec:supp_baselines}
\paragraph{Shared setup.}
All methods receive the 32 input views of \cref{sec:supp_eval} together with the ground-truth poses and intrinsics.
Images are passed at their native resolution, and each method resizes them as it requires.
Depth predictions are fused into a mesh by one shared TSDF fusion~\cite{curlessVolumetricMethodBuilding1996} with 1\,cm voxels, 4\,cm truncation, and 4.5\,m maximum depth as in GenRecon~\cite{schmidGenReconBridgingGenerative2026}, keeping the 50 largest connected components.
All methods that use sparse points share one COLMAP~\cite{schonbergerStructurefrommotionRevisited2016a} triangulation of the 32 views at the ground-truth poses.
Beyond this, each method follows its own released protocol where it benefits from it. 
Our setup largely follows T3lescope~\cite{noguchiT3lescopeArbitraryResolutionHighFidelity2026}.

\paragraph{2DGS.}
We optimize 2DGS~\cite{huang2DGaussianSplatting2024b} at full resolution for 30k iterations, initialized from points that COLMAP triangulates from the 32 views at the fixed ground-truth poses, with depth ratio 1 and distortion weight 10.
Its own TSDF meshing uses the shared voxel size, truncation, maximum depth, and component count.

\paragraph{Depth Anything 3.}
We use DA3-GIANT-1.1~\cite{linDepthAnything32025a}, conditioned on the ground-truth poses and intrinsics, with all views in one pass.
Full frames overestimate the depth of the wide ScanNet++ frames, so we split frames that are wider than $100^\circ$ horizontally into four narrower virtual cameras. Each is rotated to the center of its quadrant with a centered principal point, as the camera encoding of DA3 assumes. This affects only ScanNet++, while Replica and MuSHRoom frames are used as they are.
Metric scale comes from the similarity transform that DA3 fits between its predicted and the input cameras.
DA3 is trained on renders of the eight Replica scenes.
It is also trained on ScanNet++, but uses a disjoint training set, so we keep ranking it.

\paragraph{MapAnything.}
We use the released model of MapAnything~\cite{keethaMapanythingUniversalFeedforward2026}, conditioned on the ground-truth poses and intrinsics, with all views in one pass.
Its released training split contains all of our ScanNet++ evaluation scenes.

\paragraph{Murre.}
We use the released checkpoint of Murre~\cite{guoMultiviewReconstructionSfmguided2025} with its default settings. Each view receives as sparse depth the points of the 32-view triangulation that it observes.
Instead of Murre's own fusion, which assumes a fixed image size, we use the shared TSDF fusion.
Views with fewer than 10 sparse depth pixels, for which the release cannot fit a scale, are skipped. This only affects MuSHRoom, with 42 of 320 views.

\paragraph{GenRecon.}
We use the released checkpoints with two crops per frame, the stronger of the two input modes of the release (\cref{sec:supp_recon}).
GenRecon places its chunks from filtered structure-from-motion points, of which too few remain from 32 views for any chunk to be placed.
We therefore place its chunks from the ground-truth scene extent, using 500k points sampled uniformly on the ground-truth mesh.

\paragraph{Scan completion.}
We follow the station protocol of Seen2Scene~\cite{mengSeen2SceneCompletingRealistic2026}.
The stations of a scene are sorted by file name, the first $\max(1, \lfloor 0.1 N \rfloor)$ of the $N$ stations are the input, and all stations are the target.
We evaluate on the first 25 ScanNet++ scenes of the test split of Seen2Scene, for all of which the input is a single station.
The released code of Seen2Scene fails on the largest of these scenes, which we leave out for every method.
For Seen2Scene, we use its variant without object boxes, with sliding-window completion of $256^3$ patches at 20\,\% overlap and 50 sampling steps.
As in its release, the scene box is the bounding box of the full laser scan, which gives Seen2Scene the extent of the held-out stations.
We extend the completed height to this box and remove the maximum scene size of the released code, so that every scene is completed as a whole.
For NKSR~\cite{huangNeuralKernelSurface2023}, we use the kitchen-sink checkpoint with 2\,cm voxels and the per-point normals stored in the full-resolution scans, oriented towards their station.
To stay within memory limits, we thin the input to one point per 5\,mm voxel.
Our teacher samples with the settings that generate the student targets (\cref{tab:supp_sampling}).
Its chunks are placed and merged as in \cref{sec:supp_inference}, where the lattice covers the same scene box as for Seen2Scene.
The variant with images receives all DSLR images of the scene, to mimic its task in our pipeline.

\section{Additional Reconstruction Results}
\label{sec:supp_recon}

\renewcommand{\dblfloatpagefraction}{0.8}
\begin{table*}[p]
\centering
\small
\renewcommand{\arraystretch}{0.95}
\setlength{\tabcolsep}{3.5pt}
\caption{Scene reconstruction on ScanNet++ against the scan rays, as in \cref{tab:main}. Results in italics come from methods trained on the evaluated scenes and are not ranked. The best, second, and third results are marked in red, orange, and yellow.}
\label{tab:supp_snpp}
\begin{tabular}{@{}lcccccccccccccc@{}}
\toprule
& \multicolumn{3}{c}{Distance (cm)} & \multicolumn{3}{c}{2\,cm} & \multicolumn{3}{c}{5\,cm} & \multicolumn{3}{c}{10\,cm} & \multicolumn{2}{c}{Normals} \\
\cmidrule(lr){2-4} \cmidrule(lr){5-7} \cmidrule(lr){8-10} \cmidrule(lr){11-13} \cmidrule(lr){14-15}
Method & Acc.$\downarrow$ & Comp.$\downarrow$ & CD$\downarrow$ & P$\uparrow$ & R$\uparrow$ & F$\uparrow$ & P$\uparrow$ & R$\uparrow$ & F$\uparrow$ & P$\uparrow$ & R$\uparrow$ & F$\uparrow$ & NC$\uparrow$ & NC$_{\mathrm{all}}$$\uparrow$ \\
\midrule
2DGS & 8.90 & 13.97 & 11.43 & 38.7 & 26.8 & 31.5 & 59.9 & 48.7 & 53.4 & 73.9 & 66.2 & 69.5 & 63.5 & 73.7 \\
Murre & 9.92 & 11.99 & 10.95 & 27.7 & 19.8 & 22.9 & 52.9 & 46.5 & 49.3 & 70.7 & 69.7 & 70.0 & 64.8 & 73.3 \\
MapAnything & \textit{1.90} & \textit{6.23} & \textit{4.07} & \textit{71.2} & \textit{54.5} & \textit{61.4} & \textit{94.5} & \textit{80.0} & \textit{86.4} & \textit{98.6} & \textit{90.0} & \textit{93.9} & \textit{82.4} & \textit{83.5} \\
DA3 (full frames) & 8.43 & 14.63 & 11.53 & 22.6 & 15.2 & 17.9 & 50.2 & 39.7 & 43.7 & 70.7 & 59.6 & 63.9 & 65.5 & 75.6 \\
DA3 (split frames) & \cellcolor{yellow!45}2.56 & 7.03 & 4.80 & \cellcolor{yellow!45}62.7 & \cellcolor{yellow!45}49.5 & \cellcolor{yellow!45}55.1 & \cellcolor{yellow!45}89.0 & \cellcolor{yellow!45}77.3 & \cellcolor{yellow!45}82.5 & \cellcolor{yellow!45}96.6 & 89.9 & \cellcolor{yellow!45}93.0 & 83.0 & 84.5 \\
GenRecon (center crop) & 4.01 & 5.13 & 4.57 & 42.8 & 34.5 & 38.1 & 79.5 & 72.5 & 75.8 & 93.9 & 90.8 & 92.3 & 84.9 & 86.4 \\
GenRecon (two crops) & 3.84 & \cellcolor{yellow!45}4.80 & \cellcolor{yellow!45}4.32 & 47.1 & 38.8 & 42.5 & 82.1 & 75.3 & 78.5 & 94.1 & \cellcolor{yellow!45}91.3 & 92.6 & \cellcolor{yellow!45}85.0 & \cellcolor{yellow!45}86.5 \\
\cmidrule(l){1-15}
Ours (512) & \cellcolor{orange!35}1.84 & \cellcolor{orange!35}3.79 & \cellcolor{orange!35}2.81 & \cellcolor{orange!35}78.3 & \cellcolor{orange!35}69.1 & \cellcolor{orange!35}73.4 & \cellcolor{red!35}96.4 & \cellcolor{orange!35}92.0 & \cellcolor{red!35}94.1 & \cellcolor{red!35}98.4 & \cellcolor{red!35}96.6 & \cellcolor{red!35}97.4 & \cellcolor{orange!35}88.9 & \cellcolor{orange!35}89.5 \\
Ours & \cellcolor{red!35}1.78 & \cellcolor{red!35}3.70 & \cellcolor{red!35}2.74 & \cellcolor{red!35}81.0 & \cellcolor{red!35}71.9 & \cellcolor{red!35}76.1 & \cellcolor{orange!35}96.2 & \cellcolor{red!35}92.1 & \cellcolor{red!35}94.1 & \cellcolor{orange!35}98.2 & \cellcolor{red!35}96.6 & \cellcolor{red!35}97.4 & \cellcolor{red!35}89.1 & \cellcolor{red!35}89.6 \\
\bottomrule
\end{tabular}

\vspace{0.6em}
\caption{Scene reconstruction on ScanNet++ against the mesh provided with the dataset, marked as in \cref{tab:supp_snpp}.}
\label{tab:supp_snpp_mesh}
\begin{tabular}{@{}lcccccccccccccc@{}}
\toprule
& \multicolumn{3}{c}{Distance (cm)} & \multicolumn{3}{c}{2\,cm} & \multicolumn{3}{c}{5\,cm} & \multicolumn{3}{c}{10\,cm} & \multicolumn{2}{c}{Normals} \\
\cmidrule(lr){2-4} \cmidrule(lr){5-7} \cmidrule(lr){8-10} \cmidrule(lr){11-13} \cmidrule(lr){14-15}
Method & Acc.$\downarrow$ & Comp.$\downarrow$ & CD$\downarrow$ & P$\uparrow$ & R$\uparrow$ & F$\uparrow$ & P$\uparrow$ & R$\uparrow$ & F$\uparrow$ & P$\uparrow$ & R$\uparrow$ & F$\uparrow$ & NC$\uparrow$ & NC$_{\mathrm{all}}$$\uparrow$ \\
\midrule
2DGS & 9.77 & 13.87 & 11.82 & 34.9 & 28.3 & 31.2 & 57.5 & 49.4 & 52.9 & 72.6 & 66.3 & 69.0 & 63.5 & 73.7 \\
Murre & 10.80 & 11.57 & 11.18 & 24.3 & 20.5 & 22.1 & 50.1 & 47.7 & 48.7 & 68.8 & 70.8 & 69.6 & 64.8 & 73.3 \\
MapAnything & \textit{2.14} & \textit{5.67} & \textit{3.91} & \textit{66.0} & \textit{58.7} & \textit{62.0} & \textit{92.6} & \textit{83.7} & \textit{87.7} & \textit{98.0} & \textit{91.8} & \textit{94.6} & \textit{82.4} & \textit{83.5} \\
DA3 (full frames) & 9.10 & 14.64 & 11.87 & 18.7 & 15.4 & 16.7 & 46.5 & 40.1 & 42.5 & 67.8 & 59.5 & 62.7 & 65.5 & 75.6 \\
DA3 (split frames) & \cellcolor{yellow!45}2.92 & 6.54 & 4.73 & \cellcolor{yellow!45}57.6 & \cellcolor{yellow!45}53.0 & \cellcolor{yellow!45}55.1 & \cellcolor{yellow!45}86.5 & \cellcolor{yellow!45}80.1 & \cellcolor{yellow!45}83.0 & \cellcolor{yellow!45}95.9 & 91.4 & \cellcolor{yellow!45}93.4 & 83.0 & 84.5 \\
GenRecon (center crop) & 4.36 & 4.85 & 4.60 & 38.1 & 36.4 & 37.2 & 76.6 & 74.8 & 75.7 & 93.0 & 91.9 & 92.4 & 84.9 & 86.4 \\
GenRecon (two crops) & 4.19 & \cellcolor{yellow!45}4.53 & \cellcolor{yellow!45}4.36 & 42.4 & 41.1 & 41.7 & 79.3 & 77.8 & 78.5 & 93.2 & \cellcolor{yellow!45}92.3 & 92.8 & \cellcolor{yellow!45}85.0 & \cellcolor{yellow!45}86.5 \\
\cmidrule(l){1-15}
Ours (512) & \cellcolor{orange!35}2.06 & \cellcolor{orange!35}3.29 & \cellcolor{orange!35}2.68 & \cellcolor{orange!35}73.8 & \cellcolor{orange!35}74.8 & \cellcolor{orange!35}74.3 & \cellcolor{red!35}94.7 & \cellcolor{red!35}95.1 & \cellcolor{red!35}94.9 & \cellcolor{red!35}97.8 & \cellcolor{red!35}97.6 & \cellcolor{red!35}97.7 & \cellcolor{orange!35}88.9 & \cellcolor{orange!35}89.5 \\
Ours & \cellcolor{red!35}2.00 & \cellcolor{red!35}3.21 & \cellcolor{red!35}2.60 & \cellcolor{red!35}76.5 & \cellcolor{red!35}77.8 & \cellcolor{red!35}77.1 & \cellcolor{orange!35}94.6 & \cellcolor{red!35}95.1 & \cellcolor{orange!35}94.8 & \cellcolor{orange!35}97.7 & \cellcolor{red!35}97.6 & \cellcolor{orange!35}97.6 & \cellcolor{red!35}89.1 & \cellcolor{red!35}89.6 \\
\bottomrule
\end{tabular}

\vspace{0.6em}
\caption{Scene reconstruction on Replica, marked as in \cref{tab:supp_snpp}.}
\label{tab:supp_replica}
\begin{tabular}{@{}lcccccccccccccc@{}}
\toprule
& \multicolumn{3}{c}{Distance (cm)} & \multicolumn{3}{c}{2\,cm} & \multicolumn{3}{c}{5\,cm} & \multicolumn{3}{c}{10\,cm} & \multicolumn{2}{c}{Normals} \\
\cmidrule(lr){2-4} \cmidrule(lr){5-7} \cmidrule(lr){8-10} \cmidrule(lr){11-13} \cmidrule(lr){14-15}
Method & Acc.$\downarrow$ & Comp.$\downarrow$ & CD$\downarrow$ & P$\uparrow$ & R$\uparrow$ & F$\uparrow$ & P$\uparrow$ & R$\uparrow$ & F$\uparrow$ & P$\uparrow$ & R$\uparrow$ & F$\uparrow$ & NC$\uparrow$ & NC$_{\mathrm{all}}$$\uparrow$ \\
\midrule
2DGS & 10.22 & 10.76 & 10.49 & \cellcolor{yellow!45}43.1 & 36.6 & \cellcolor{yellow!45}39.6 & 55.9 & 50.5 & 53.0 & 67.3 & 64.3 & 65.7 & 70.2 & 83.0 \\
Murre & 5.56 & 5.04 & 5.30 & 41.8 & \cellcolor{yellow!45}37.7 & \cellcolor{yellow!45}39.6 & 69.6 & 68.3 & 68.9 & 85.1 & 87.3 & 86.2 & 80.7 & 84.1 \\
MapAnything & \cellcolor{yellow!45}3.54 & \cellcolor{yellow!45}4.31 & \cellcolor{yellow!45}3.92 & 38.1 & 33.8 & 35.8 & \cellcolor{yellow!45}77.2 & \cellcolor{yellow!45}72.8 & \cellcolor{yellow!45}74.9 & \cellcolor{yellow!45}94.8 & \cellcolor{yellow!45}91.8 & \cellcolor{yellow!45}93.2 & \cellcolor{yellow!45}89.3 & 89.9 \\
DA3 & \textit{0.80} & \textit{1.40} & \textit{1.10} & \textit{96.5} & \textit{89.7} & \textit{93.0} & \textit{99.8} & \textit{96.1} & \textit{97.9} & \textit{100.0} & \textit{98.0} & \textit{99.0} & \textit{94.7} & \textit{95.0} \\
GenRecon (center crop) & 7.61 & 12.61 & 10.11 & 30.4 & 27.3 & 28.7 & 62.6 & 59.4 & 60.8 & 81.2 & 78.2 & 79.4 & 83.3 & 91.0 \\
GenRecon (two crops) & 7.16 & 10.57 & 8.86 & 32.0 & 29.4 & 30.6 & 64.5 & 62.2 & 63.1 & 82.5 & 80.3 & 81.1 & 85.1 & \cellcolor{yellow!45}91.4 \\
\midrule
Ours (512) & \cellcolor{orange!35}1.40 & \cellcolor{orange!35}1.43 & \cellcolor{orange!35}1.41 & \cellcolor{orange!35}82.1 & \cellcolor{orange!35}80.3 & \cellcolor{orange!35}81.2 & \cellcolor{orange!35}97.5 & \cellcolor{orange!35}97.5 & \cellcolor{orange!35}97.5 & \cellcolor{red!35}99.5 & \cellcolor{orange!35}99.4 & \cellcolor{red!35}99.5 & \cellcolor{orange!35}93.9 & \cellcolor{orange!35}94.0 \\
Ours & \cellcolor{red!35}1.26 & \cellcolor{red!35}1.28 & \cellcolor{red!35}1.27 & \cellcolor{red!35}86.1 & \cellcolor{red!35}84.3 & \cellcolor{red!35}85.2 & \cellcolor{red!35}98.3 & \cellcolor{red!35}98.1 & \cellcolor{red!35}98.2 & \cellcolor{red!35}99.5 & \cellcolor{red!35}99.5 & \cellcolor{red!35}99.5 & \cellcolor{red!35}94.5 & \cellcolor{red!35}94.6 \\
\bottomrule
\end{tabular}

\vspace{0.6em}
\caption{Scene reconstruction on MuSHRoom, marked as in \cref{tab:supp_snpp}.}
\label{tab:supp_mushroom}
\begin{tabular}{@{}lcccccccccccccc@{}}
\toprule
& \multicolumn{3}{c}{Distance (cm)} & \multicolumn{3}{c}{2\,cm} & \multicolumn{3}{c}{5\,cm} & \multicolumn{3}{c}{10\,cm} & \multicolumn{2}{c}{Normals} \\
\cmidrule(lr){2-4} \cmidrule(lr){5-7} \cmidrule(lr){8-10} \cmidrule(lr){11-13} \cmidrule(lr){14-15}
Method & Acc.$\downarrow$ & Comp.$\downarrow$ & CD$\downarrow$ & P$\uparrow$ & R$\uparrow$ & F$\uparrow$ & P$\uparrow$ & R$\uparrow$ & F$\uparrow$ & P$\uparrow$ & R$\uparrow$ & F$\uparrow$ & NC$\uparrow$ & NC$_{\mathrm{all}}$$\uparrow$ \\
\midrule
2DGS & 26.41 & 55.33 & 40.87 & 10.1 & 4.1 & 5.6 & 23.2 & 10.9 & 14.2 & 37.6 & 18.8 & 23.9 & 29.1 & 59.6 \\
Murre & 14.72 & 38.74 & 26.73 & 17.1 & 8.6 & 11.1 & 39.4 & 23.4 & 28.3 & 59.6 & 38.4 & 45.1 & 49.7 & 69.5 \\
MapAnything & 7.26 & 20.61 & 13.93 & 15.4 & 9.2 & 11.4 & 44.2 & 29.7 & 35.1 & 77.9 & 55.8 & 64.2 & 68.6 & 79.3 \\
DA3 & \cellcolor{yellow!45}3.70 & 16.18 & 9.94 & \cellcolor{yellow!45}48.6 & \cellcolor{yellow!45}30.9 & \cellcolor{yellow!45}37.3 & \cellcolor{yellow!45}84.5 & 58.0 & \cellcolor{yellow!45}67.9 & \cellcolor{red!35}94.6 & 69.6 & 79.3 & 74.2 & 82.1 \\
GenRecon (center crop) & 8.24 & 8.29 & 8.27 & 29.5 & 26.3 & 27.8 & 60.6 & 58.7 & 59.6 & 80.4 & 79.0 & 79.7 & 75.4 & 81.5 \\
GenRecon (two crops) & 7.50 & \cellcolor{yellow!45}7.35 & \cellcolor{yellow!45}7.42 & 30.1 & 27.6 & 28.7 & 61.7 & \cellcolor{yellow!45}60.4 & 61.0 & 82.2 & \cellcolor{yellow!45}81.6 & \cellcolor{yellow!45}81.9 & \cellcolor{yellow!45}77.2 & \cellcolor{yellow!45}82.2 \\
\midrule
Ours (512) & \cellcolor{red!35}3.47 & \cellcolor{red!35}3.59 & \cellcolor{red!35}3.53 & \cellcolor{orange!35}55.6 & \cellcolor{orange!35}52.7 & \cellcolor{orange!35}54.1 & \cellcolor{orange!35}86.0 & \cellcolor{orange!35}86.8 & \cellcolor{orange!35}86.4 & \cellcolor{orange!35}93.9 & \cellcolor{red!35}95.2 & \cellcolor{red!35}94.5 & \cellcolor{orange!35}82.6 & \cellcolor{orange!35}83.9 \\
Ours & \cellcolor{orange!35}3.48 & \cellcolor{orange!35}3.62 & \cellcolor{orange!35}3.55 & \cellcolor{red!35}56.4 & \cellcolor{red!35}53.3 & \cellcolor{red!35}54.8 & \cellcolor{red!35}86.2 & \cellcolor{red!35}87.0 & \cellcolor{red!35}86.6 & \cellcolor{yellow!45}93.8 & \cellcolor{red!35}95.2 & \cellcolor{red!35}94.5 & \cellcolor{red!35}82.9 & \cellcolor{red!35}84.3 \\
\bottomrule
\end{tabular}
\end{table*}

\cref{tab:supp_snpp,tab:supp_snpp_mesh,tab:supp_replica,tab:supp_mushroom} report all metrics of \cref{sec:supp_eval} per dataset, with distances in cm and all other metrics in \%.
On ScanNet++, we additionally evaluate against the mesh provided with the dataset instead of the scan rays.
DA3 is listed with and without the splitting of wide frames, which only affects ScanNet++.
We report the stronger split variant in the main paper.
Without the splitting of wide frames, DA3 reaches an F-score at 5\,cm of 43.7\,\% on ScanNet++, against 82.5\,\% with it.
GenRecon is listed with the two input modes of its release.
Its mode for ScanNet++ (\texttt{Scannet\_colmap}) takes one centered square crop of every frame, which discards 33\,\% of a frame on ScanNet++, 43\,\% on Replica, and 26\,\% on MuSHRoom.
Its mode for smartphone captures (\texttt{Iphone}) takes two square crops at the ends of the long side of a frame, which together cover the whole frame.
We refer to the two modes as center crop and two crops.
Two crops improves over center crop on all three datasets, by 0.25 to 1.25\,cm in CD, and is the variant of the main paper.

\paragraph{Comparison.}
On Replica, DA3 is trained on the evaluated scenes.
Its results there are an outlier also against its own results on the other datasets, with an F-score at 2\,cm of 93.0\,\% on Replica against 55.1\,\% on ScanNet++ and 37.3\,\% on MuSHRoom.
We therefore do not compare to it on Replica.
Among the methods that are not trained on the evaluated scenes, our models are the best in every metric on all three datasets.
The single exception is the precision at 10\,cm on MuSHRoom, where DA3 is higher by less than one point.
Our model at 1024 is generally slightly better than the one at 512, most clearly at the strictest threshold.

\paragraph{Reference mesh.}
These findings do not depend on the reference.
Evaluating against the dataset mesh (\cref{tab:supp_snpp_mesh}) instead of the scan rays (\cref{tab:supp_snpp}) changes the results only slightly and leaves the comparison between the methods unchanged.
We report the mesh reference only here, as the scan rays are the more direct measurement.
The normal consistency is identical in both tables, as it is computed on the mesh in both cases.

\paragraph{Normal consistency.}
The limit of 20\,cm mainly lowers the normal consistency of methods whose surfaces are incomplete or misplaced, \eg, from 59.6 to 29.1\,\% for 2DGS on MuSHRoom.
The normal consistency limit generally does not affect top-3 rankings, except for Replica, where GenRecon outperforms MapAnything without it.

\section{Texture Evaluation}
\label{sec:supp_texture}

\begin{table*}[!t]
\centering
\small
\setlength{\tabcolsep}{5pt}
\caption{Prompts of the VLM judge.}
\label{tab:supp_prompts}
\begin{tabular}{@{}lp{2.6cm}p{12.2cm}@{}}
\toprule
Criterion & Images & Prompt \\
\midrule
Fidelity & photo, two renders & The reference is a photograph of an indoor scene. Image 1 and Image 2 are two renderings of the same scene from the same camera position. Pink areas are anonymized in all images; ignore them. Which rendering reproduces the reference photograph more faithfully in colours, materials, brightness, shading and shadows? Answer with a single digit: 1 or 2. \\
\midrule
Material & photo, two renders & The reference is a photograph of an indoor scene. Image 1 and Image 2 are two renderings of the same scene from the same camera position. Pink areas are anonymized in all images; ignore them. Ignore any differences in lighting, brightness, shading and shadows. Which rendering reproduces the colours and materials of the surfaces in the reference photograph more faithfully? Answer with a single digit: 1 or 2. \\
\midrule
Realism & two images & Both images show the same indoor scene from the same camera position. Pink areas are anonymized; ignore them. Which image shows fewer signs of computer rendering: blurry or smeared texture, blotchy or noisy surfaces, visible seams, colours bleeding across object edges, missing or flat shadows, or lighting that does not fit the room? Answer with a single digit: 1 or 2. \\
\bottomrule
\end{tabular}
\end{table*}

\begin{table*}[!t]
\centering
\small
\setlength{\tabcolsep}{4pt}
\caption{Texture evaluation with all readouts. Logits gives the win shares of \cref{tab:texture_eval} and Answers those of the sampled answers. The photo takes part in the realism comparison only, and its KID is the floor between the two halves of the photos. KID is scaled by $10^3$. PSNR, LPIPS, and DISTS are set in italics and not ranked, as they depend directly on the lighting.}
\label{tab:supp_texture_full}
\begin{tabular}{@{}lcccccccccc@{}}
\toprule
& \multicolumn{3}{c}{Logits (\%)} & \multicolumn{3}{c}{Answers (\%)} & \multicolumn{4}{c}{Image Metrics} \\
\cmidrule(lr){2-4} \cmidrule(lr){5-7} \cmidrule(lr){8-11}
Method & Fidelity$\uparrow$ & Material$\uparrow$ & Realism$\uparrow$ & Fidelity$\uparrow$ & Material$\uparrow$ & Realism$\uparrow$ & KID$\downarrow$ & PSNR$\uparrow$ & LPIPS$\downarrow$ & DISTS$\downarrow$ \\
\midrule
GenRecon~\cite{schmidGenReconBridgingGenerative2026} & 7 & 7 & 31 & 12 & 13 & 27 & 12.5 & \textit{18.1} & \textit{0.288} & \textit{0.155} \\
Ours (PBR) & 54 & 54 & 52 & 55 & 57 & 55 & 10.4 & \textit{19.4} & \textit{0.241} & \textit{0.137} \\
Ours (RGB) & \cellcolor{red!35}90 & \cellcolor{red!35}89 & \cellcolor{red!35}67 & \cellcolor{red!35}83 & \cellcolor{red!35}80 & \cellcolor{red!35}68 & \cellcolor{red!35}9.1 & \textit{23.3} & \textit{0.191} & \textit{0.129} \\
\midrule
\textit{Captured Photo} & -- & -- & \textit{99} & -- & -- & \textit{100} & \textit{4.9} & -- & -- & -- \\
\bottomrule
\end{tabular}
\end{table*}

\paragraph{Scenes and views.}
We use the ScanNet++ scenes and input views of \cref{sec:supp_eval}.
The held-out views are up to 10 DSLR test frames per scene in which the mesh covers at least 25\,\% of the image, 249 in total.
The geometry is the completion of the teacher from all stations and the input views, with its holes filled and the mesh simplified for texturing.
GenRecon textures the same mesh from the same views, after we encode the mesh in its own chunks.

\paragraph{Lighting.}
The materials of our model and of GenRecon need lighting to be compared to a photo, which we estimate from the input photos.
We place light sources where the input photos are saturated, \eg, at lamps and windows, and render the textured scene once per light source in Cycles~\cite{blender}.
The image of a scene under all lights is the sum of these renders, each scaled by the strength of its light, to which we add an ambient term, the diffuse color times the ambient occlusion.
We therefore only fit one non-negative RGB strength per light and for the ambient term, together with one exposure gain per photo, so that this sum matches the input photos under a robust least-squares loss.
The lighting can thus not adapt to individual surfaces, and it never sees the held-out photos.
The RGB texture already contains the lighting of the scene and is rendered as pure emission.
For the judge, every render receives one gain per channel that matches its mean color to the photo, as the exposure of a held-out photo cannot be predicted.
Anonymized pixels are painted in the same color in all images.

\paragraph{Judge.}
The judge is Qwen3-VL-32B-Instruct~\cite{baiQwen3VLTechnicalReport2025} with the prompts of \cref{tab:supp_prompts}.
All images are shown as full frames with a long side of 1024 pixels.
For fidelity and material, the judge sees the captured photo as reference and the renders of two methods and names the render that is closer to the photo.
For realism, it sees two images without a reference and names the more realistic one, and the captured photo takes part as a fourth candidate.
Every pair is asked in both image orders.
We do not use the answer itself but the probabilities that the judge assigns to the two possible answers, which give a graded preference instead of a binary one.
For each order, we take the difference between the log-probabilities of the two answers, average it over both orders, and map it to a preference between 0 and 1 with a sigmoid, which we refer to as the logit readout.
A bias of the judge towards the first or the second image shifts both orders equally and cancels in this average.
The share of a method in \cref{tab:texture_eval} is its mean preference over the comparisons with the other two methods, not including the photo.
\cref{tab:supp_texture_full} additionally lists the shares that result from counting answers.
For these, we sample three answers per order, and a method wins a comparison if the majority names it in both orders, while a verdict that changes with the order counts as a tie.
Both readouts rank the methods identically in every criterion, and the sampled answers only show a smaller spread in fidelity and material.
Against the renders, the captured photo wins 99\,\% of its realism comparisons, so a clear gap to real images remains.

\paragraph{Validation of the judge.}
We validate the judge with three checks (\cref{tab:supp_judge}).
First, we show the judge pairs of identical images, for which neither answer is correct.
Its sampled answers name the first image for more than 95\,\% of these pairs, \ie, they are strongly biased towards the image position.
Second, we measure the order consistency, \ie, how often the majority answer for two methods stays the same when the image order is swapped, which holds for only about two thirds of the comparisons.
These two checks are why we report the logit readout, in which the bias cancels.
Third, we test whether the judge notices visible defects.
We degrade the RGB renders of our model with blur at three strengths and with blotches, \ie, random discs in a wrong color, and report how often the logit readout prefers the original.
As a sanity check, we also replace a render by its mean color, which we refer to as flat color.
The judge prefers the original over blurred and blotched copies in nearly all comparisons of every criterion.
It always prefers it over the flat color in fidelity and material, but only in 83\,\% of the comparisons in realism, where the prompt asks for signs of rendering, which an image without content does not show.

\begin{table}[!h]
\centering
\small
\setlength{\tabcolsep}{4pt}
\caption{Checks of the VLM judge in \%. Identical pairs gives the share of sampled answers that name the first of two identical images, and order consistency the share of comparisons whose majority answer does not change with the image order. The last three rows give the share of comparisons in which the judge prefers our RGB render over its degraded copy.}
\label{tab:supp_judge}
\begin{tabular}{@{}lccc@{}}
\toprule
Check & Fidelity & Material & Realism \\
\midrule
Identical pairs & 95.9 & 96.9 & 99.7 \\
Order consistency & 69.5 & 65.1 & 63.1 \\
\midrule
Blur & 100.0 & 100.0 & 99.1 \\
Blotches & 100.0 & 100.0 & 100.0 \\
Flat color & 100.0 & 100.0 & 82.7 \\
\bottomrule
\end{tabular}
\end{table}

\begin{table*}[!t]
\centering
\small
\setlength{\tabcolsep}{3.5pt}
\caption{Ablation of \cref{tab:ablation} with all metrics, as defined in \cref{sec:supp_eval}. All variants are evaluated after 24k iterations.}
\label{tab:supp_ablation}
\begin{tabular}{@{}lcccccccccccccc@{}}
\toprule
& \multicolumn{3}{c}{Distance (cm)} & \multicolumn{3}{c}{2\,cm} & \multicolumn{3}{c}{5\,cm} & \multicolumn{3}{c}{10\,cm} & \multicolumn{2}{c}{Normals} \\
\cmidrule(lr){2-4} \cmidrule(lr){5-7} \cmidrule(lr){8-10} \cmidrule(lr){11-13} \cmidrule(lr){14-15}
Variant & Acc.$\downarrow$ & Comp.$\downarrow$ & CD$\downarrow$ & P$\uparrow$ & R$\uparrow$ & F$\uparrow$ & P$\uparrow$ & R$\uparrow$ & F$\uparrow$ & P$\uparrow$ & R$\uparrow$ & F$\uparrow$ & NC$\uparrow$ & NC$_{\mathrm{all}}$$\uparrow$ \\
\midrule
\multicolumn{15}{@{}l}{\textit{Shape stage at 512}} \\
Base & 2.86 & 5.88 & 4.37 & 53.3 & 44.6 & 48.5 & 88.5 & 81.4 & 84.7 & 96.5 & 92.7 & 94.5 & 85.0 & 86.0 \\
+ Fine lifting & 2.38 & 4.62 & 3.50 & 66.7 & 57.8 & 61.9 & 92.7 & 87.1 & 89.8 & 97.1 & 95.0 & 96.0 & 87.2 & 87.9 \\
+ Teacher targets & \cellcolor{red!35}2.15 & \cellcolor{red!35}4.36 & \cellcolor{red!35}3.26 & \cellcolor{red!35}68.0 & \cellcolor{red!35}59.0 & \cellcolor{red!35}63.1 & \cellcolor{red!35}94.1 & \cellcolor{red!35}89.2 & \cellcolor{red!35}91.6 & \cellcolor{red!35}97.9 & \cellcolor{red!35}96.2 & \cellcolor{red!35}97.0 & \cellcolor{red!35}87.5 & \cellcolor{red!35}88.2 \\
\midrule
\multicolumn{15}{@{}l}{\textit{Shape stage at 1024}} \\
+ Fine lifting & 2.21 & 4.40 & 3.30 & 72.0 & 63.1 & 67.2 & 93.4 & 88.3 & 90.8 & 97.2 & 95.2 & 96.2 & 87.3 & 88.1 \\
+ Teacher targets & \cellcolor{red!35}1.96 & \cellcolor{red!35}4.14 & \cellcolor{red!35}3.05 & \cellcolor{red!35}74.5 & \cellcolor{red!35}65.4 & \cellcolor{red!35}69.6 & \cellcolor{red!35}94.9 & \cellcolor{red!35}90.4 & \cellcolor{red!35}92.6 & \cellcolor{red!35}97.9 & \cellcolor{red!35}96.1 & \cellcolor{red!35}97.0 & \cellcolor{red!35}88.0 & \cellcolor{red!35}88.7 \\
\bottomrule
\end{tabular}
\end{table*}

\begin{figure*}[!t]
\centering
\includegraphics[width=\textwidth]{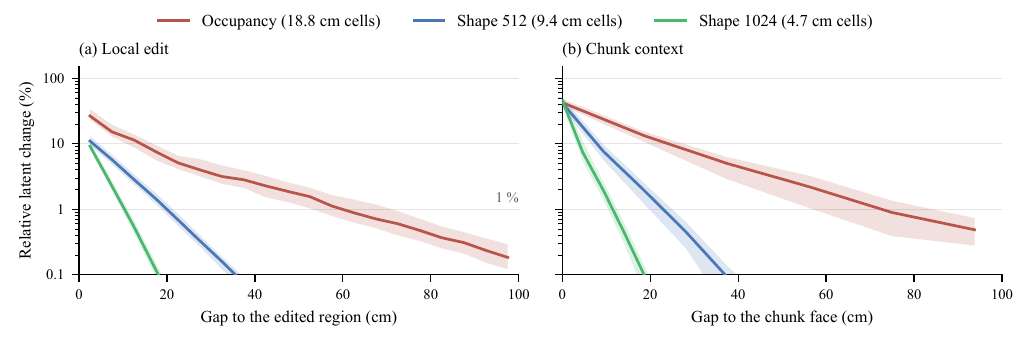}
\caption{Locality of the latents. Change of a latent, relative to the distance between unrelated tokens, against its gap to (a) a local edit of the input and (b) the face of the chunk. Lines are medians and bands the range between the quartiles.}
\label{fig:supp_locality}
\end{figure*}

\paragraph{Image metrics.}
KID~\cite{binkowskiDemystifyingMmdGans2018} uses the pooled Inception-v3~\cite{szegedyRethinkingInceptionArchitecture2016} features and the unbiased estimator with a polynomial kernel.
We split the scenes into two halves and compare the renders of one half only to the photos of the other, so that no render meets the photo of its own view.
The value is the mean over 100 random subsets per direction.
The same estimate between the photos of the two halves gives the floor that a perfect method would reach.
PSNR, LPIPS~\cite{zhangUnreasonableEffectivenessDeep2018a}, and DISTS~\cite{dingImageQualityAssessment2020} are computed against the photo of the same view on the pixels that all methods cover.
These metrics compare single views and require a render to match its photo exactly, which depends directly on the lighting, so we do not rank by them.
KID compares the distributions of renders and photos instead, so we keep it next to the judge.
The three per-view metrics nevertheless order the methods in the same way as the judge and KID (\cref{tab:supp_texture_full}).

\section{Ablation Details}
\label{sec:supp_ablation}

The base model of \cref{tab:ablation} replaces our lifting with that of GenRecon and keeps everything else.
Its image features are the DINOv3 patch features at an image size of 512 pixels without NAF upsampling.
They are lifted directly onto the latent grid, \ie, with $r = 1$, where every cell takes the feature of the nearest patch, without camera information.
The adaptation of the pretrained model, the metric chunking, the synthetic training data, and all training settings are the same.
We did not train the base model at 1024 for compute reasons.
The row with fine lifting is our student trained on the synthetic data only, and the row with teacher targets is the student of the main paper.
All rows are evaluated after 24k iterations with the same batch size.
They follow our ScanNet++ protocol (\cref{tab:main}), and \cref{tab:supp_ablation} lists them with all metrics.
The fine lifting improves every metric and has its largest effect at the strictest threshold, where the F-score at 2\,cm rises from 48.5 to 61.9\,\%.
The teacher targets improve every metric further at both resolutions, in precision as well as in recall.
Every row is one training of the pipeline, \ie, of one occupancy and one shape model, where the occupancy model is shared between the two resolutions.

\section{Latent Locality}
\label{sec:supp_locality}

Our models generate latents of the autoencoders of TRELLIS.2, which are trained on single objects and kept frozen.
This raises two questions for our method:
First, a simpler alternative to completing the scans with a teacher would be to encode the partial scans directly and to mask the latents of their unobserved regions during training.
Leaving aside how such targets and masks would be obtained, do the unobserved regions leak into the latents of their observed neighbors?
Second, our models operate on chunks of a scene, and every training target is the latent of a chunk that is encoded without the scene around it.
Does this missing context change its latents?
To answer both questions, we measure how far a latent is influenced by its surroundings in all three stages, once for a local edit of the input and once for the context of a chunk.
In our chunks of 3\,m, a cell of the occupancy latent covers 18.8\,cm, and a token of the shape and texture latents covers 9.4\,cm at 512 and 4.7\,cm at 1024.
We use 64 chunks from the validation scenes of SAGE, one per scene.

\paragraph{Setup.}
In both experiments, we encode a chunk twice, once as it is and once with a change, and compare the two latents of every token that the change does not touch.
For the local edit, the change is to delete the geometry inside a ball with a radius of 25\,cm, with four balls per chunk.
For the texture latent, we instead keep the geometry and paint the surface inside the ball.
For the chunk context, the second encoding is that of a chunk that is shifted by 75\,cm along one axis.
The tokens in the region that both chunks share then cover the same content, but each chunk ends at a different face.
For every token, we report how much its latent changes and how far it is from the change.
The change is the distance between its two latents in percent of the median distance between two random tokens of the chunk, so that 0\,\% means an unaffected latent and 100\,\% a latent that is as different as that of unrelated content.
The gap is the distance from the region that the token covers to the ball, or to the nearest chunk face at which one of the two chunks ends.
A local latent is one whose change vanishes within a small gap.

\begin{table}[!h]
\centering
\small
\setlength{\tabcolsep}{5pt}
\caption{Gap in cm at which the change of a latent falls below 10 and 1\,\%. The local edit of the texture latent is the painted surface.}
\label{tab:supp_locality}
\begin{tabular}{@{}lccccc@{}}
\toprule
& & \multicolumn{2}{c}{Local edit} & \multicolumn{2}{c}{Chunk context} \\
\cmidrule(lr){3-4} \cmidrule(l){5-6}
Latent & Cell (cm) & 10\,\% & 1\,\% & 10\,\% & 1\,\% \\
\midrule
Occupancy & 18.8 & 14 & 60 & 24 & 73 \\
Shape (512) & 9.4 & 3 & 20 & 8 & 23 \\
Shape (1024) & 4.7 & $<$5 & 10 & 4 & 11 \\
Texture & 4.7 & 6 & 14 & 3 & 11 \\
\bottomrule
\end{tabular}
\end{table}

\paragraph{Results.}
\cref{fig:supp_locality} shows the change over the gap, and \cref{tab:supp_locality} lists the gaps at which it falls below 10 and 1\,\%.
The shape and texture latents are comparatively local.
At 1024, their change falls below 1\,\% within 10 to 14\,cm, \ie, two to three tokens, and that of the shape latent at 512 within 20 to 23\,cm.
The occupancy latent is far less local.
Its change falls below 1\,\% only at 60\,cm from an edit and at 73\,cm from a chunk face, \ie, after three to four of its cells.
In a chunk of 3\,m, only 14\,\% of the volume lies farther than 73\,cm from every face, so the occupancy latent reflects where the chunk was cut in most of its volume.
This reach is a property of the latents and not of the decoded geometry.
After decoding, a local edit changes fewer than one in 10{,}000 occupancy cells that lie farther than 5\,cm away, and its effect on the shape and the texture there is below the reconstruction error of the autoencoders.
The decoders thus ignore most of the context that a latent carries, but a model that generates these latents has to reproduce it.

\paragraph{Observations in the latent space.}
The local edit answers the first question.
The occupancy latent near an observed surface depends on geometry that lies tens of centimeters away. 
For this reason, a simple masked objective that supervises only observed latents would be hard to implement with pretrained autoencoders, as the observed latents could not serve as clean targets while potentially missing context.
On the other hand, while the shape latents are local, they would require knowing all surfaces within a local context of two to three tokens, which is non-trivial to determine or capture, especially for the high-fidelity regions where real-world geometry differs most from synthetic data.
Seen2Scene~\cite{mengSeen2SceneCompletingRealistic2026} avoids this by training its autoencoder to handle unobserved regions explicitly. 

\paragraph{Chunk context.}
For the second question, the missing context does change the latents, and for the occupancy stage in most of a chunk.
Every training target is the latent of an isolated chunk, so the models learn to generate occupancy latents that reflect where their chunk ends.
At scene-level inference, neighboring chunks are combined in their overlap of 75\,cm after every solver step (\cref{sec:supp_inference}).
The two chunks disagree far into this overlap even where their geometry agrees, so combining them averages two different latents.
Moreover, a latent that is consistent across a scene, as the autoencoder would encode it with full context, never occurs among the training targets and may lie outside of what the models have learned to generate.
We see this as one cause of the inconsistencies of scene-level inference noted in the main paper (\cref{sec:exp_limitations}), and expect it to apply to other methods that assemble scenes from chunks.
A possible solution to this would be to encode the training targets together with their surrounding geometry, or from the full scene. We leave this for future work.

\begin{table*}[!t]
\centering
\scriptsize
\setlength{\tabcolsep}{2pt}
\caption{Scan completion on 24 ScanNet++ scenes from one laser station per scene, all metrics. Known is the surface observed by the input station, and the unknown surface is split by its distance to the nearest input return. For -- a method reconstructs no surface within 5\,cm of any return in that range. + Images additionally receives all images of the scene and is set in italics, as the baselines have no such input.}
\label{tab:scan_completion_full}
\begin{tabular}{@{}lcccccccccccccccccccc@{}}
\toprule
& \multicolumn{5}{c}{Known} & \multicolumn{5}{c}{0--0.5\,m} & \multicolumn{5}{c}{0.5--1\,m} & \multicolumn{5}{c}{1--2\,m} \\
\cmidrule(lr){2-6} \cmidrule(lr){7-11} \cmidrule(lr){12-16} \cmidrule(lr){17-21}
Method & CD$\downarrow$ & F@2$\uparrow$ & F@5$\uparrow$ & F@10$\uparrow$ & NC$\uparrow$ & CD$\downarrow$ & F@2$\uparrow$ & F@5$\uparrow$ & F@10$\uparrow$ & NC$\uparrow$ & CD$\downarrow$ & F@2$\uparrow$ & F@5$\uparrow$ & F@10$\uparrow$ & NC$\uparrow$ & CD$\downarrow$ & F@2$\uparrow$ & F@5$\uparrow$ & F@10$\uparrow$ & NC$\uparrow$ \\
\midrule
NKSR~\cite{huangNeuralKernelSurface2023} & 0.38 & 96.7 & \cellcolor{red!35}99.6 & \cellcolor{red!35}99.9 & 95.9 & 6.23 & 43.2 & 65.0 & 77.2 & 72.5 & -- & -- & -- & -- & -- & -- & -- & -- & -- & -- \\
Seen2Scene~\cite{mengSeen2SceneCompletingRealistic2026} & 1.14 & 90.5 & 96.8 & 98.5 & 93.1 & 4.73 & 54.8 & 76.1 & 87.4 & 77.6 & 15.03 & 32.1 & 45.2 & 60.1 & 65.8 & 30.68 & 19.5 & 28.8 & 39.7 & 47.0 \\
\midrule
Teacher & \cellcolor{red!35}0.33 & \cellcolor{red!35}97.6 & 99.3 & 99.8 & \cellcolor{red!35}96.4 & \cellcolor{red!35}3.09 & \cellcolor{red!35}68.8 & \cellcolor{red!35}85.5 & \cellcolor{red!35}92.9 & \cellcolor{red!35}82.7 & \cellcolor{red!35}11.57 & \cellcolor{red!35}50.8 & \cellcolor{red!35}60.4 & \cellcolor{red!35}67.4 & \cellcolor{red!35}68.5 & \cellcolor{red!35}28.45 & \cellcolor{red!35}32.3 & \cellcolor{red!35}37.1 & \cellcolor{red!35}41.7 & \cellcolor{red!35}48.9 \\
\textit{+ Images} & \textit{0.37} & \textit{97.2} & \textit{98.9} & \textit{99.6} & \textit{96.4} & \textit{1.70} & \textit{76.4} & \textit{93.3} & \textit{97.8} & \textit{87.8} & \textit{2.54} & \textit{74.8} & \textit{92.1} & \textit{96.3} & \textit{90.9} & \textit{2.72} & \textit{62.2} & \textit{87.3} & \textit{95.8} & \textit{87.1} \\
\bottomrule
\end{tabular}

\end{table*}

\begin{figure*}[!t]
\centering
\includegraphics[width=\textwidth]{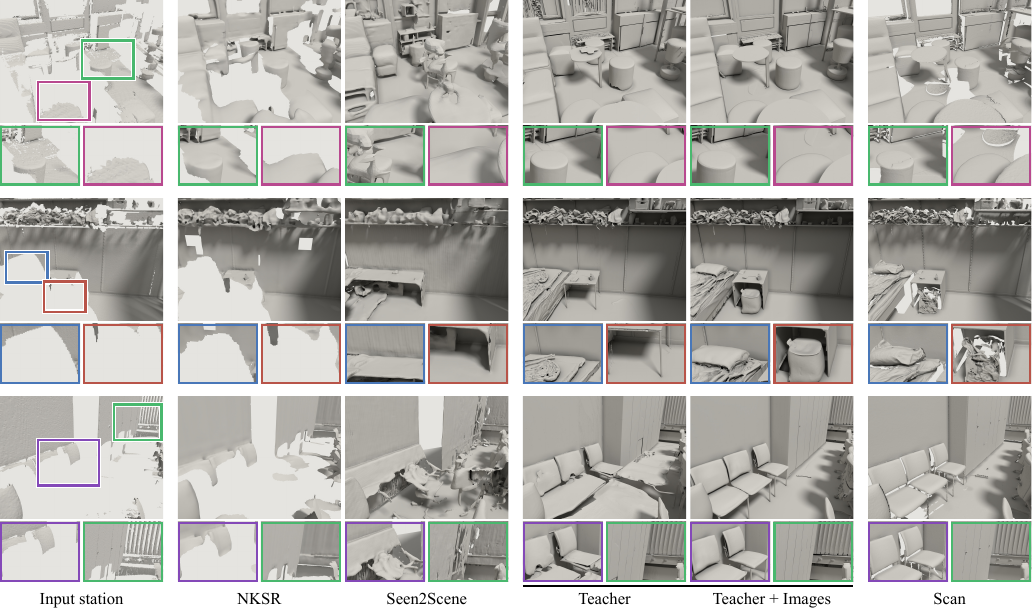}
\caption{Scan completion from one laser station on ScanNet++, with two close-ups per scene. Scan is the mesh of all stations, and pale regions are missing or unobserved. Teacher + Images additionally receives all images of the scene. From the scan alone, the teacher completes the scene and closes holes that remain in the scan of all stations (top). With the images, it also recovers objects that the station does not observe (middle) and separates chairs whose seats it otherwise fuses (bottom).}
\label{fig:supp_scan_completion}
\end{figure*}

\section{Scan Completion Results}
\label{sec:supp_scan_completion}

\cref{tab:scan_completion_full} extends \cref{tab:scan_completion} of the main paper to all metrics.
The metrics of a range are averaged over the scenes with at least 500 returns in it.
The three ranges of the unknown surface hold 78, 12, and 7\,\% of the unknown returns and are scored on 24, 20, and 9 scenes, so the results far from the input rest on fewer scenes.
The remaining 3\,\% of the unknown returns lie farther than 2\,m from the input and are not shown.

\paragraph{Known surface.}
On the known surface, the metrics show whether a method respects its input.
NKSR fits a surface to the input points, whereas Seen2Scene and the teacher generate the scene and are not bound to them.
The teacher nevertheless reproduces the known surface as accurately as NKSR, with an F-score at 2\,cm of 97.6\,\% against 96.7\,\%, and more accurately than Seen2Scene with 90.5\,\%.
Its completions thus do not come at the expense of the observed surface, which is what their use as training targets requires.

\paragraph{Unknown surface.}
On the unknown surface, the teacher is the best in every metric and every range, without using images.
All methods degrade with the distance to the input, however.
Between 1 and 2\,m, the teacher reaches an F-score at 5\,cm of only 37.1\,\% and a CD of 28.45\,cm, so its completions are of little use at this distance.
Without images, not only the placement but also the quality of the completed geometry declines with the distance, as the normal consistency falls from 82.7 to 48.9\,\% over the three ranges.
The images resolve both, and with them the F-score at 5\,cm and the normal consistency stay above 87\,\% and the CD below 3\,cm in every range.
\cref{fig:supp_scan_completion} shows examples with and without the images.

\paragraph{Discussion.}
This evaluation puts the teacher in a different setting than our pipeline does.
There, it receives all stations and the images of a scene and completes one chunk at a time, and chunks with much unobserved space are discarded (\cref{sec:supp_data}), so it rarely has to complete a surface that lies far from every return.
Our setup is accordingly not optimized for scan completion.
The teacher sees inputs with the scan but without images in only 5\,\% of its training samples (\cref{sec:supp_training}).
During training, it is also provided with a random subset of the stations of a chunk (\cref{sec:supp_data}) instead of a single station per scene.
Regions as far from every return as the outer ranges of \cref{tab:scan_completion_full} are therefore rare during training.
The results could likely be improved significantly by adapting the hyperparameters, the training setup and data, and the scene-level inference to this task.


\end{document}